\pdfoutput=1
\documentclass[10pt,twocolumn,letterpaper]{article}

\usepackage[pagenumbers]{cvpr} %

\makeatletter
\renewcommand\paragraph{\@startsection{paragraph}{4}{\z@}{6pt}{-1em}{\normalfont\normalsize\bfseries}}
\makeatother

\definecolor{cvprblue}{rgb}{0.21,0.49,0.74}
\usepackage[pagebackref,breaklinks,colorlinks,allcolors=cvprblue]{hyperref}
\usepackage{booktabs}
\usepackage{xcolor}
\usepackage{graphicx}

\colorlet{teachergray}{black!65}
\usepackage{multirow}
\usepackage{makecell}
\usepackage{pgfplots}
\pgfplotsset{compat=1.18}
\usepackage[most]{tcolorbox}
\usepackage{alltt}
\definecolor{plotblue}{HTML}{2A78D6}
\definecolor{plotorange}{HTML}{EB6834}
\definecolor{boxframe}{HTML}{4A4A4A}
\definecolor{boxback}{HTML}{F4F4F2}
\definecolor{tagcolor}{HTML}{1C5CAB}
\newtcolorbox{promptbox}[1]{enhanced, colback=boxback, colframe=boxframe, coltitle=white,
  fonttitle=\bfseries\small, title={#1}, arc=1.5mm, boxrule=0.5pt,
  left=5pt, right=5pt, top=4pt, bottom=4pt, toptitle=2pt, bottomtitle=2pt}
\newcommand{\tg}[1]{\textcolor{tagcolor}{#1}}   %
\newcommand{\lit}[1]{\texttt{#1}}              %
\newcommand{\litb}[1]{\textbf{\texttt{#1}}}    %
\newcommand{\tgb}[1]{\textbf{\textcolor{tagcolor}{#1}}} %
\newcommand{\sbod}{SoundingBoxes-OpenData}

\def\confName{CVPR}
\def\confYear{2027}

\title{SoundingBoxes: What, When, and Where Sounds Occur in Videos}

\author{
Mengyu Yang$^{1*}$ \quad Oriol Nieto$^{2}$ \quad Johannes Imort$^{2}$ \quad Anqi Yang$^{2}$ \quad Zhiwen Cao$^{2}$\\
Naji Khosravan$^{2}$ \quad James Hays$^{1}$ \quad Justin Salamon$^{2}$ \quad Bryan Russell$^{2}$ \quad Prem Seetharaman$^{2}$\\[0.6em]
$^{1}$Georgia Institute of Technology \qquad $^{2}$Adobe Research\\[0.4em]
{\normalsize \url{https://soundingboxes.github.io/}}
}

\begin{document}
\twocolumn[{%
\renewcommand\twocolumn[1][]{#1}%
\maketitle
\vspace{-1em}
\centering
\includegraphics[width=0.98\linewidth]{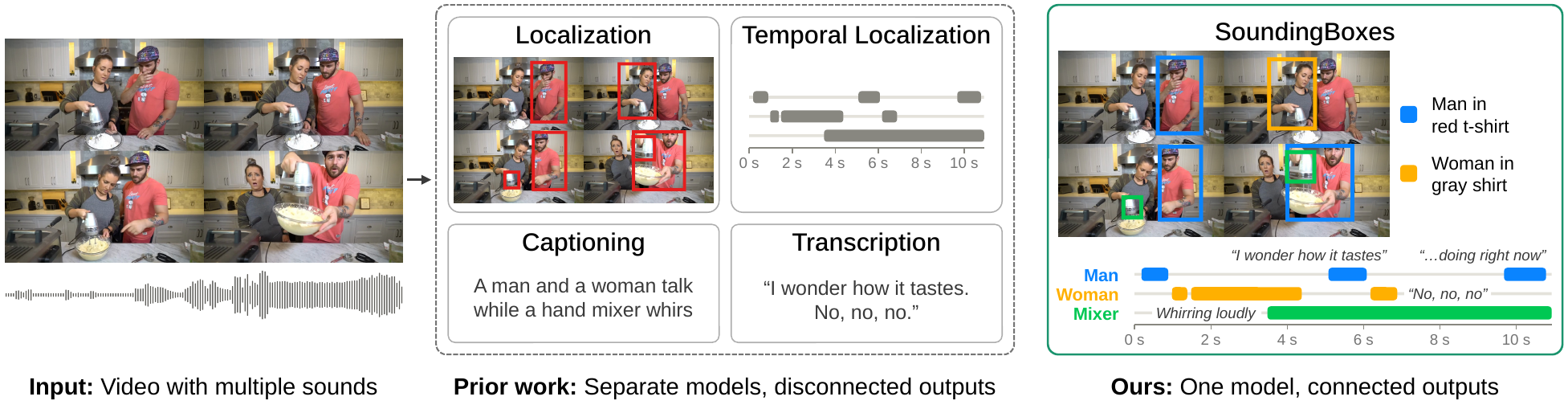}
\captionsetup{hypcap=false}
\captionof{figure}{\textbf{Left:} Given an input video with associated audio, we seek to perform audio-visual understanding tasks like spatial and temporal localization, captioning, and transcription. \textbf{Middle:} Each task is typically handled by its own specialized model, resulting in disconnected outputs that cannot be linked to each other. \textbf{Right:} SoundingBoxes is a single omni-modal model that predicts all tasks jointly, describing what each sound is, when it occurs, and where its source is in the video. 
\vspace{2em}}
\label{fig:teaser}
}]

\begin{abstract}
Understanding the sounds in a video requires knowing what each sound is, when it occurs, and where it is coming from. Existing works address these questions through separate tasks, such as sound source localization, diarization, sound event detection, and captioning, leading to specialized models and disconnected outputs. We instead unify these into one task called dense audio-visual grounding and train a single model, SoundingBoxes, that jointly captions, timestamps, transcribes, and localizes every sound event. To train our model, we develop an annotation pipeline that cascades specialized and reasoning models to generate labels at scale. On a new benchmark that evaluates all three jointly, SoundingBoxes nearly doubles the accuracy of Gemini 3.1 Pro. It also achieves the state of the art on sound source localization and speaker attribution, while remaining competitive on timestamping and captioning.
\end{abstract}   
\vspace{-1em}
\section{Introduction}
\label{sec:intro}

Sound often provides important information about a depicted scene in a video. It can help identify events that happen off-screen or provide complementary cues to visual signals. For example, we can see that a person is speaking, but with audio, we know what they are saying. Thus, to fully understand what is happening in a video, we must consider all the sounds that occur and connect them to the visual scene. To do so, a system has to know \textit{what} each sound is, \textit{when} it occurs, and \textit{where} its source is in the video, with all three answers linked to each other. In practice, such capabilities can automatically generate richer captions for deaf and hard-of-hearing viewers that describe not only what is heard, but also who or what is making each sound. 

{\renewcommand{\thefootnote}{*}\footnotetext{Work done during an internship at Adobe Research.}}Currently, these three components are handled by separate tasks, such as sound source localization~\cite{malard2026unlocking}, captioning~\cite{kim2019audiocaps, chen2025avocado}, sound event detection~\cite{mesaros2021sed}, and diarization~\cite{xu2022avaavd}. Each task has its own set of models, which only perform part of the audio-visual understanding we require, and their outputs are disconnected. As illustrated in~\cref{fig:teaser}, one model can localize sound sources with bounding boxes and another can caption the sounds, but nothing links the sources in the caption to the bounding boxes. Meanwhile, recent omni-modal models extend large language models (LLMs) to process audio, vision, and language jointly, making them natural candidates for identifying the what, when, and where of sounds in video. However, our experiments find that even frontier models like Gemini 3.1 Pro~\cite{gemini31pro} still struggle to answer all three accurately at once.
 
Yet in other domains~\cite{openai2025competitive}, LLMs have proven far more effective than individual, specialized models. While the latter focus on architectural improvements, LLMs focus on scale, both in data and model size. In our work, we investigate whether the same principles can advance audio-visual understanding. We therefore formalize the \textbf{dense audio-visual grounding} task, which involves identifying \textit{what} sounds occur in a video, \textit{when} they occur, and \textit{where} they are coming from. A single task also means we can train a single model, so we introduce \textbf{SoundingBoxes} and build it on the same principles that make current LLMs so powerful: 1) richly annotated data and 2) data at scale. 

Since labels that link together all this information do not exist, we introduce an automatic data annotation pipeline that consists of a cascade of both specialized and general reasoning models. This pipeline is inspired by prior approaches for automatically generated training data~\cite{Kirillov2023sam, liu2023llava}. Starting from an initial set of noisy captions predicted from audio only, the pipeline refines the captions by using visual cues and then uses powerful reasoning models to ground on-screen sounds to specific sources in the video. For each sound event, the pipeline outputs a caption, timestamps for when the sound starts and ends, and bounding boxes of the sound source across multiple frames. Speech events are also transcribed and attributed to a registry of all unique speakers in the video. On its own, this pipeline nearly doubles the Grounding F1 of Gemini 3.1 Pro (56.8 vs.\ 31.2), but it is expensive, chaining together six models with 1.1T total parameters and averaging 35 model calls per clip.

To make dense audio-visual grounding practical, we distill the pipeline into a single model. We annotate 400K training videos and finetune Qwen3-Omni~\cite{xu2025qwen3omni} to predict all of this information in a single forward pass with 4.9B active parameters. The resulting model, SoundingBoxes, not only replaces the pipeline at a fraction of the cost, but also outperforms it on the joint task. We also train \sbod{} on publicly available videos and find that it performs comparably to or better than SoundingBoxes on most tasks.

To evaluate dense audio-visual grounding directly, we annotate a 300-clip benchmark and show that SoundingBoxes nearly doubles the accuracy of Gemini 3.1 Pro. Against specialized models on individual tasks, our model also achieves state-of-the-art accuracy on DiaDemBench~\cite{chen2026diadem} for speaker attribution and AVATAR~\cite{Choi_2025_ICCV} for sound source localization, nearly tripling the accuracy of LAIP~\cite{malard2026unlocking} on single-sound events. Our contributions are:

\begin{enumerate}
    \item The dense audio-visual grounding task, which unifies the what, when, and where of sounds in video, and its corresponding Grounding F1 metric
    \item A data annotation pipeline that produces linked labels for the what, when, and where of sounds
    \item The AVATAR-300 benchmark for evaluating dense audio-visual grounding
    \item Our SoundingBoxes model, which achieves the state of the art on our task and several individual tasks
\end{enumerate}
\section{Related Work}
\label{sec:related_work}

\paragraph{Sound Source Localization} The goal of sound source localization is to identify where in a video a sound is coming from. Existing methods are mostly self-supervised and use contrastive learning to train audio and vision encoders on unlabeled videos~\cite{chen2021localizing,mo2022localizing,mo2022closer,liu2022exploiting,sun2023learning,Choi_2025_ICCV,malard2026unlocking}. A heatmap of the sound source is then predicted by taking the cosine similarity between the audio embedding and visual patch embeddings. Subsequent works improve on this framework by mining hard negatives~\cite{chen2021localizing} and enforcing transformation equivariance~\cite{liu2022exploiting}. However, these methods only address the \textit{where} of dense audio-visual grounding and cannot describe what the sound is or when it occurs. Meanwhile, our model predicts all three jointly.

\begin{figure*}[t]
  \centering
   \includegraphics[width=0.95\linewidth]{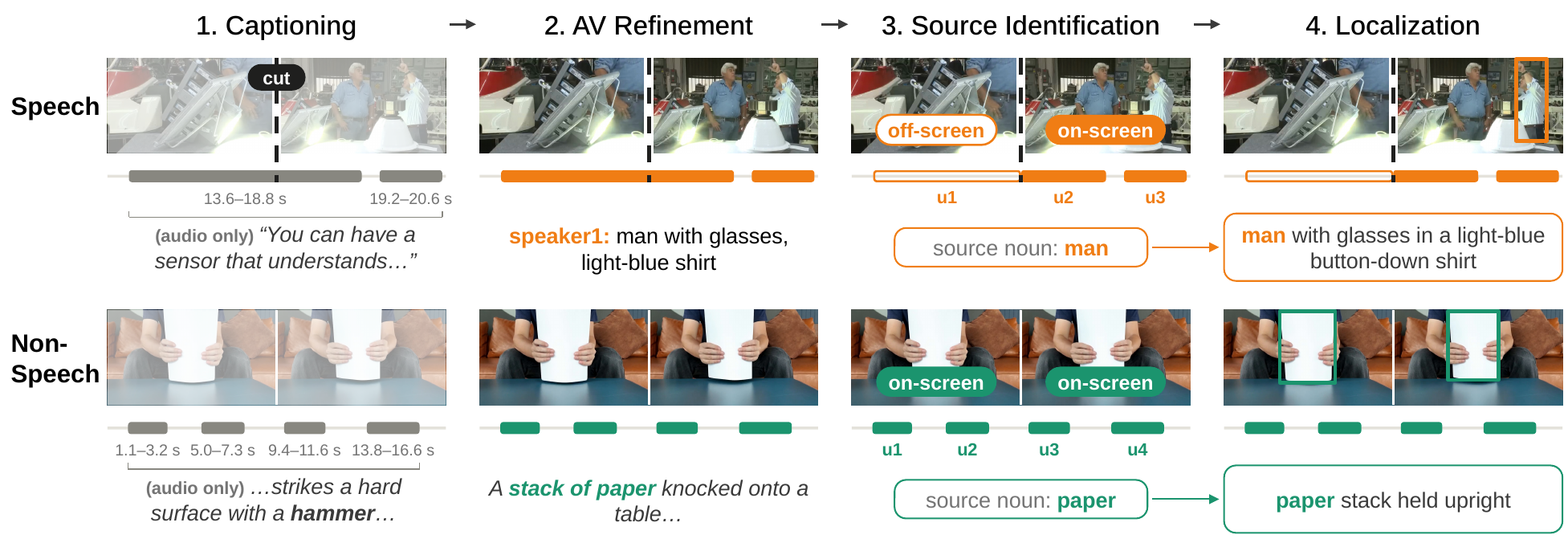}
   \vspace{-0.5em}
   \caption{Overview of our data annotation pipeline. \textbf{Stage 1:} TAC2~\cite{bhosale2026tac2} generates audio-only captions and timestamps, and we detect any scene cuts in the video using TransNet V2~\cite{soucek2020transnetv2}. \textbf{Stage 2:} We introduce visual cues to refine the audio-only caption using an audio-visual diarization model for speech events and MiMo-V2.6-Pro~\cite{mimov26} for non-speech events. \textbf{Stage 3:} Sound events are divided into non-overlapping \textit{units} (\textbf{u} in the figure), whose borders are defined by the start/end of a sound or a scene cut. Qwen3.8~\cite{qwen38} determines if each unit is on- or off-screen and proposes the \textit{source noun} for on-screen sounds. \textbf{Stage 4:} Qwen3.8 then identifies the instance of the source noun responsible for the sound and LocateAnything~\cite{wang2025locateanything} annotates that instance with bounding boxes across four frames per unit.}
   \label{fig:pipeline}
\end{figure*}

\paragraph{Diarization} Speaker diarization determines who spoke when in a recording. Audio-only methods either cluster speaker embeddings~\cite{snyder2018xvector,bredin2023pyannote} or predict each speaker's activity end-to-end~\cite{fujita2019eend}, while audio-visual methods add cues such as lip motion and face visibility~\cite{chung2019whosaidthat,he2022eeavd,xu2022avaavd}. Recent LLM-based models also jointly diarize and transcribe speech, both from audio~\cite{moss_transcribe_diarize_2026} and in video captioning~\cite{chen2026diadem}. However, these methods do not localize the speakers in the video, which our model does with bounding boxes.

\paragraph{Sound Event Captioning and Timestamping} Sound event detection identifies which sounds occur in an audio clip and when they start and end, typically over a closed set of classes~\cite{mesaros2021sed,kong2020panns}. Audio captioning instead describes sounds with free-form text~\cite{kim2019audiocaps,drossos2020clotho}, and TAC~\cite{kumar2026tac,bhosale2026tac2} combines the two by predicting captions with timestamps for each sound event. For videos, audio-visual event localization methods use visual cues to timestamp events~\cite{tian2018ave,tian2020avvp,geng2023dense}, but are still limited to a closed set of categories. Our model predicts open-vocabulary audio-visual captions with timestamps while also localizing the source of each sound.

\paragraph{Omni-Modal Models} Omni-modal models extend LLMs to jointly process audio, vision, and language. Early works connect pretrained audio and visual encoders to an LLM~\cite{zhang2023videollama,sun2024videosalmonn,fu2024vita,liu2025ola}, while recent models scale up data and model size~\cite{xu2025qwen25omni,xu2025qwen3omni,gemini31pro}. However, our experiments show that they still struggle with our task off-the-shelf.
\section{Task Definition}
\label{sec:task}

Our work aims to create a model that describes in detail the information about all sounds that occur in a video, both speech and non-speech. Towards this goal, we introduce the \textbf{dense audio-visual grounding} task, which involves predicting \textit{what} sounds are present in a video, \textit{when} each sound starts and ends, and \textit{where} the sound sources are.

\paragraph{What} A video can contain multiple, possibly overlapping, sound events. We seek to describe what those sounds are. For non-speech sounds, this involves a caption containing descriptions about the sound. For speech events, transcriptions are included as well.

\paragraph{When} For each sound event, the task also requires video-level timestamps for when it starts and ends. Sound events may have pauses in between, so the task requires start/end timestamps for every window of when the sound actually occurs. Furthermore, the pauses between windows may be short, so a resolution of 0.1s is needed. 

\paragraph{Where} Sounds can occur either on- or off-screen. Our task requires models to determine this for each sound event and, for on-screen sounds, spatially localize the object making the non-speech sound or the person responsible for the speech event by drawing a bounding box. The caption should also describe the source visually.

\paragraph{Putting It Together} Dense audio-visual grounding combines several established tasks that are usually studied independently (\eg localization, diarization). However, these tasks describe the same sound events, so inferring them separately loses the links between them. As illustrated in~\cref{fig:teaser}, separately running localization and captioning means there is no way to connect the bounding boxes to the objects described in the caption. Meanwhile, our task predicts them \textit{jointly}, so that each localized sound source is attributed to its caption, timestamps, and transcriptions. 
\section{Annotation Pipeline}
\label{sec:pipeline}

Training a model for dense audio-visual grounding requires labels that link each sound's caption, timestamps, and source boxes. No dataset provides these labels and no off-the-shelf model can produce them reliably. However, we can break the annotation into sub-problems, where each is well-served by an existing model. We therefore design an annotation pipeline that cascades both specialized and general reasoning models separated into four main stages: 1) Initial Caption Generation, 2) Audio-Visual Refinement, 3) Source Identification, and 4) Localization. \cref{fig:pipeline} illustrates each of these stages for an example speech event (top) and non-speech event (bottom), which are processed differently during the second stage.

\subsection{Initial Caption Generation}

In the first stage, we generate captions from audio only using TAC2~\cite{bhosale2026tac2}. TAC2 (Timestamped Audio Captioning) is an audio-only model that predicts captions and start/end timestamps for each sound event from an input mixture. For speech events, the captions transcribe the speech and describe the characteristics of the voice (\eg pitch, gender, emotion). TAC2's timestamps have a resolution of 0.1s, and an event can contain multiple timestamp windows if there are pauses in between instances of the sound. 

\subsection{Audio-Visual Refinement}

While TAC2 provides detailed captions describing the sound, there are cases, such as the non-speech caption from Stage 1 in~\cref{fig:pipeline}, where predicting the source of the sound from audio alone can be ambiguous. The second stage introduces visual cues, handled differently for speech and non-speech events.

First, all speech events in a video are passed to a model similar to MOSS-Transcribe-Diarize~\cite{moss_transcribe_diarize_2026} that performs audio-visual diarization. Its inputs are the transcriptions and timestamps from the first stage along with video frames at 2 FPS. It then outputs a speaker registry that identifies the set of unique speakers in the video, provides visual descriptions of each speaker if they are on-screen while only describing the voice if off-screen, and assigns each speech event to one of those speakers.

Then, for non-speech events, we use MiMo-V2.6-Pro~\cite{mimov26}, an omni-modal model, to refine the initial captions from TAC2. TAC2's audio-only caption establishes a sound event's presence and timing, but it oftentimes fails to accurately describe the source. In~\cref{fig:pipeline}, TAC2 describes the non-speech sound as a hammer striking a hard surface, while in reality it is a stack of paper being knocked against a table. We prompt MiMo to analyze the video during each sound's intervals and use visual evidence to identify the likeliest source of the sound. If needed, MiMo then rewrites the caption.

TAC2 often treats the noise floor of the audio as a sound event (\eg room tone, hiss) so MiMo removes these uninformative ambience events. The omni-modal model also acts as a final check against hallucinated sound events, where it verifies that each sound event described by TAC2 is actually heard in the video. The refinement for the whole video is done in a single pass through MiMo. 

\subsection{Source Identification}

\begin{figure*}[t]
  \centering
   \includegraphics[width=0.98\linewidth]{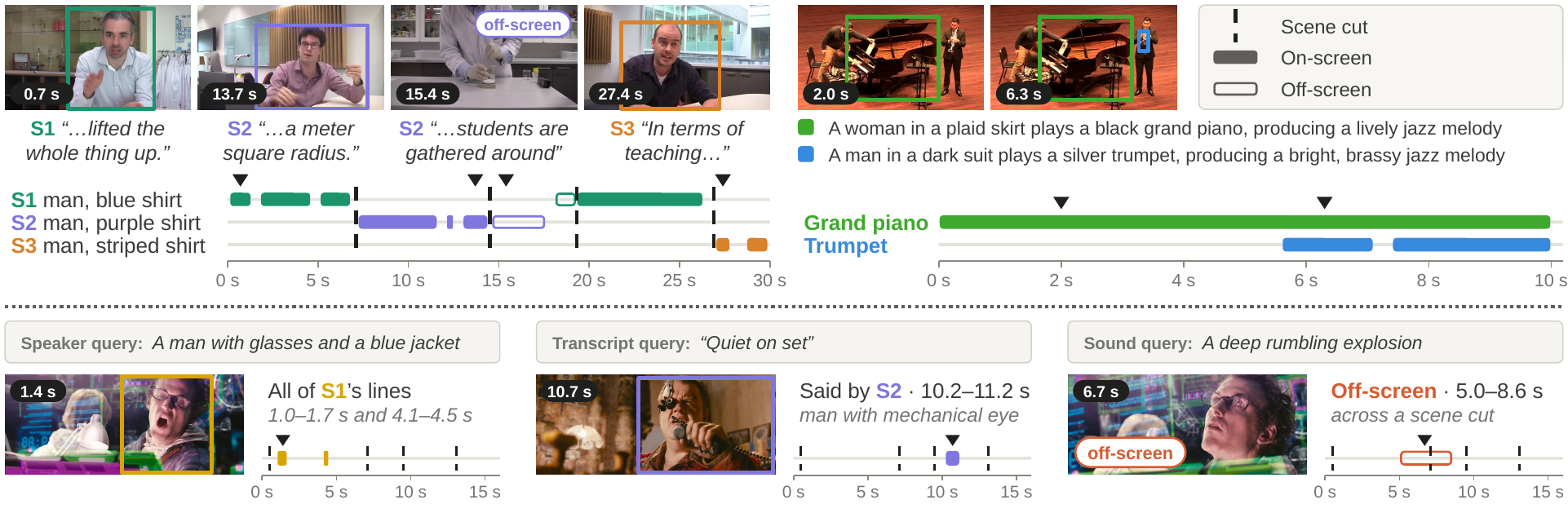}
   \vspace{-0.5em}
  \caption{Qualitative examples of our model's predictions. The timeline shows when each sound event occurs and whether it is on- or off-screen. Triangles ($\blacktriangledown$) mark the times of the representative frames shown above, where the sound sources are localized with bounding boxes. \textbf{Top: Open mode}. SoundingBoxes predicts captions, timestamps, and bounding boxes for all sound events, along with speaker descriptions, transcriptions, and speaker attributions for speech. \textbf{Bottom: Caption-query mode}. On the same video, the user can query SoundingBoxes by 1) speaker description, which returns all of their speech events, 2) transcript, which returns its timestamp and speaker, and 3) sound caption, which returns its timestamp and location.}
   \label{fig:qualitative}
\end{figure*}

In the Source Identification stage of the pipeline, we determine whether each sound event \textit{unit} is on-screen or off-screen and the object class of the sound source for on-screen units. Here, units are non-overlapping chunks of the sound event windows predicted by TAC2. These units are constructed by dividing up events so that each unit only resides within the same video shot. Shot boundaries are computed using TransNet V2~\cite{soucek2020transnetv2}, which predicts the timestamps of scene cuts. In~\cref{fig:pipeline}, for example, the first orange speech window occurs from 13.6s to 18.8s, with a cut at 16.9s. The units are then [13.6s, 16.9s] and [16.9s, 18.8s]. The motivation for operating on sound event units is that cuts often transition to a different visual scene, and a sound source depicted in the initial scene may be off-screen in the subsequent one. Accordingly, a single sound event may contain multiple on-/off-screen labels.

Source Identification uses Qwen3.8-27B~\cite{qwen38}, a VLM (\ie no audio support), to determine whether each unit is on-screen. To make its determination, the model is prompted to identify visual evidence that aligns with the given caption. For each on-screen unit, the model then proposes a \textit{source noun}, a short object class for the thing that produces the sound (\eg man, dog, car, drum, hammer). This noun is kept instance-agnostic to serve as a prior for localization.

\subsection{Localization}

In the final stage of the pipeline, a separate Qwen3.8 call is used to identify the specific sound-making instance of the source noun from the previous stage. To pick the source noun instance, Qwen3.8 is prompted to look for visual cues such as motion, contact, or handling that suggest sound is actually being produced by that specific object. It then predicts a reference bounding box over that object on the middle frame only to anchor its final output, an appearance-based description that uniquely identifies the instance.

We want bounding boxes across multiple frames of the sound event's duration, but we found the quality of Qwen3.8's bounding box predictions to have high variance. Instead, we use LocateAnything~\cite{wang2025locateanything}, a VLM finetuned for bounding box prediction, to provide the final set of annotations. We query LocateAnything using the instance description generated by Qwen3.8 to label the sound source with bounding boxes across four frames in each unit.
\section{Model Training}
\label{sec:training}

In~\cref{sec:pipeline}, we outlined our data annotation pipeline, which cascades specialized and reasoning models to generate labels at scale. Using this data, we train a single model that learns from the pipeline's outputs and completes all tasks jointly in one forward pass (\cref{fig:qualitative}).

\subsection{Training Data}

Using our annotation pipeline, we label a training dataset of 400K videos, each up to 30s long. Videos are curated to cover diverse audio-visual content and complexity. They can be multi-shot, cover several languages for those that include speech, and generally contain complex mixtures of multiple sounds, both on-screen and off-screen.

We also train a variant, \sbod{}, on 400K publicly available videos sourced from various datasets (\cref{sec:supp_open_data} in Supp.). These videos are labeled using the same pipeline, and we train using the same SFT recipe as SoundingBoxes, but without DPO. We remove videos that appear in our evaluation benchmarks from this set.

\subsection{Supervised Finetuning (SFT)}

In the first stage of training, we conduct supervised finetuning (SFT) using our annotated dataset. We finetune Qwen3-Omni-30B-A3B-Captioner with LoRA~\cite{hu2022lora} applied to the attention projections in the language trunk. The rest of the model is kept frozen. The LoRA weights are initialized with the adapter from TAC2~\cite{bhosale2026tac2}. Intuitively, TAC2 is trained for audio-only captioning and timestamping, which are useful skills that we can extend with our training to incorporate visual information for dense audio-visual grounding.

We train our model to accept three input modes: 1) Open mode, 2) Time-query mode, and 3) Caption-query mode. Open and caption-query modes are illustrated in~\cref{fig:qualitative}. 

\paragraph{Open mode} This is the default mode of our model, where the input is video and the model does dense audio-visual grounding over the entire duration. It describes all sounds, their time ranges, and their sources. Our model predicts bounding boxes on four frames for every event window. These frames are not deterministic and may vary across sound events.

\paragraph{Time-query mode} This mode produces the same outputs as open mode, except the user provides a list of timestamps and the model only predicts bounding boxes on frames at those specified times.

\paragraph{Caption-query mode} Finally, the user can also prompt our model with a caption of a sound in the video, and the model predicts the rest of the information about that sound only, namely the timestamps and bounding boxes. For speech events, if the model is queried with a description of a speaker, it will predict all speech events for that speaker. Instead, if the model is queried with a specific transcription, then the model will predict captions describing the speaker.

\begin{table}[t]
\centering
\footnotesize
\begin{tabular}{lccc}
\toprule
Method & When$\uparrow$ & +What$\uparrow$ & \makecell{+Where$\uparrow$\\(Grounding F1)} \\
\midrule
Gemini 3.1 Pro~\cite{gemini31pro} & 65.5 & 58.4 & 31.2 \\
Qwen3-Omni-Instruct~\cite{xu2025qwen3omni} & 31.1 & 12.1 & 2.7 \\
\midrule
\color{teachergray}Annotation pipeline & \color{teachergray}81.6 & \color{teachergray}72.2 & \color{teachergray}56.8 \\
\midrule
SoundingBoxes & \underline{84.4} & \underline{79.6} & \underline{60.8} \\
\sbod{} & \textbf{84.7} & \textbf{81.8} & \textbf{62.9} \\
\bottomrule
\end{tabular}
\caption{Dense audio-visual grounding on AVATAR-300 (F1, \%). Each column adds one criterion that the same predicted event must also satisfy: its time span (When), its source (+What), and its on-/off-screen state and box location (+Where).}
\label{tab:joint}
\end{table}

\begin{table*}[t]
\centering
\footnotesize
\begin{tabular}{lccccccc}
\toprule
 & \multicolumn{2}{c}{Single-sound} & \multicolumn{2}{c}{Mixed-sound} & \multicolumn{2}{c}{Multi-entity} & Off-screen \\
\cmidrule(lr){2-3} \cmidrule(lr){4-5} \cmidrule(lr){6-7} \cmidrule(lr){8-8}
Method & CIoU$\uparrow$ & AUC$\uparrow$ & CIoU$\uparrow$ & AUC$\uparrow$ & CIoU$\uparrow$ & AUC$\uparrow$ & TN$\uparrow$ \\
\midrule
\multicolumn{8}{c}{\textbf{Mask evaluation}} \\
\multicolumn{8}{l}{\textit{Self-supervised models}} \\
SLAVC (144k)~\cite{mo2022closer} & 9.1 & 10.6 & 6.3 & 7.9 & 6.4 & 8.0 & \textbf{96.5} \\
EZ-VSL (200k)~\cite{mo2022localizing} & 12.2 & 13.4 & 7.7 & 8.9 & 7.0 & 8.4 & \underline{95.4} \\
TAVLO (10k)~\cite{Choi_2025_ICCV} & 13.4 & 14.1 & 14.1 & 14.5 & 12.1 & 12.7 & 91.2 \\
LAIP (10k)~\cite{malard2026unlocking} & 27.6 & 27.8 & 27.4 & 27.4 & 23.7 & 23.9 & 90.9 \\
\midrule
\multicolumn{8}{l}{\textit{Omni-modal models}} \\
Gemini 3.1 Pro~\cite{gemini31pro} + SAM~3 & 55.1 & 55.6 & 38.0 & 38.6 & 46.5 & 47.2 & 92.1 \\
Qwen3-Omni-Instruct~\cite{xu2025qwen3omni} + SAM~3 & 18.4 & 20.1 & 12.9 & 14.6 & 13.0 & 14.9 & 93.1 \\
\midrule
\color{teachergray}Annotation pipeline$^\dagger$ + SAM~3 & \color{teachergray}78.5 & \color{teachergray}78.6 & \color{teachergray}70.5 & \color{teachergray}70.7 & \color{teachergray}64.4 & \color{teachergray}65.0 & \color{teachergray}83.9 \\
\midrule
SoundingBoxes + SAM~3 & \underline{81.2} & \underline{81.4} & \underline{61.9} & \underline{62.2} & \underline{63.2} & \underline{63.9} & 89.8 \\
\sbod{} + SAM~3 & \textbf{83.3} & \textbf{83.5} & \textbf{71.8} & \textbf{71.9} & \textbf{66.8} & \textbf{67.3} & 89.5 \\
\midrule\midrule
\multicolumn{8}{c}{\textbf{Box evaluation}} \\
Gemini 3.1 Pro~\cite{gemini31pro} & 60.5 & 60.7 & 51.4 & 51.5 & 50.2 & 50.4 & 81.0 \\
Qwen3-Omni-Instruct~\cite{xu2025qwen3omni} & 26.1 & 27.3 & 22.1 & 23.3 & 18.3 & 19.5 & \textbf{81.7} \\
\midrule
\color{teachergray}Annotation pipeline$^\dagger$ & \color{teachergray}80.3 & \color{teachergray}80.0 & \color{teachergray}67.6 & \color{teachergray}67.4 & \color{teachergray}67.3 & \color{teachergray}67.5 & \color{teachergray}70.0 \\
\midrule
SoundingBoxes & \underline{81.3} & \underline{81.3} & \underline{63.0} & \underline{63.2} & \underline{62.2} & \underline{62.6} & 80.5 \\
\sbod{} & \textbf{83.0} & \textbf{82.9} & \textbf{71.7} & \textbf{71.7} & \textbf{65.6} & \textbf{66.0} & \underline{81.2} \\
\bottomrule
\end{tabular}
\caption{Sound source localization results on the AVATAR~\cite{Choi_2025_ICCV} benchmark (\%). Numbers for the self-supervised models are taken from~\cite{Choi_2025_ICCV,malard2026unlocking} and parentheses indicate the number of VGGSound training videos. For mask evaluation, the boxes predicted by our model and the omni-modal baselines are converted to segmentation masks with SAM~3~\cite{carion2026sam3segmentconcepts}. Box evaluation compares the boxes directly. \textcolor{teachergray}{Annotation pipeline}: our teacher, excluded from the ranking. $^\dagger$Evaluated on AVATAR-500, a balanced subset (\cref{sec:supp_avatar500} in Supp.).}
\label{tab:avatar}
\end{table*}

\subsection{Direct Preference Optimization (DPO)}

While SFT already provides a strong model for dense audio-visual grounding, we noticed our model still struggles with speaker attribution. Speech-dominant videos, like the example in~\cref{fig:qualitative}, can have more than three speakers to keep track of across multiple shots with alternating conversations. To further enhance our model's performance on speech events, we apply DPO~\cite{rafailov2023direct}. 

Following DiaDem~\cite{chen2026diadem}, which optimizes REF, ASR, and other rewards with GRPO, we use the speaker reference accuracy (REF) metric as the DPO preference signal. For each training clip, we compute eight rollouts with our SFT model at temperature 1.0 and calculate the REF score of each prediction using our pipeline's annotation as ground truth. The highest- and lowest-scoring rollouts form each of our 8K pairs, and we train with DPO interleaved with SFT batches.
\section{Experiments}
\label{sec:experiments}

We first evaluate our model on dense audio-visual grounding, where the model must correctly predict the what, when, and where of each sound event together (\cref{sec:dense_av}). Then, we evaluate each component individually: the \textit{where} through sound source localization (\cref{sec:ssl}), the \textit{what} through speaker attribution and speech transcription (\cref{sec:diadem}) and captioning accuracy (\cref{sec:caption}), and the \textit{when} through sound event timestamping (\cref{sec:timestamp}). Importantly, our model uses \textit{the same system prompt} for every task, so it always predicts all outputs jointly. Unless noted otherwise, we compare against Gemini 3.1 Pro and Qwen3-Omni-Instruct, representing proprietary and open-source omni-modal models, which receive the same prompt to test their off-the-shelf abilities. We also report our annotation pipeline in gray for each experiment, but it is excluded from the rankings. Finally, we report \sbod{}, which is trained with SFT only (\cref{sec:training}).

\subsection{Dense Audio-Visual Grounding}
\label{sec:dense_av}

No benchmarks exist for jointly evaluating the what, when, and where of sound events in a video. Therefore, we build one from AVATAR~\cite{Choi_2025_ICCV}, a curated subset of VGGSound~\cite{Chen2020vggsound} that contains the sound categories of each source (\textit{what}) and ground truth segmentation masks and bounding boxes of all visible sound sources across five frames per clip (\textit{where}). We manually annotated the timestamps of each source in 300 clips, balanced across AVATAR's four scenarios (\textit{when}). Models are run in time-query mode on the annotated frames. We evaluate predictions at three cumulative levels: 1) \textit{When}: temporal IoU $\geq$ 0.5, 2) \textit{+What}: an LLM judge (GPT-5.4) confirms the caption names the correct source, and 3) \textit{+Where}: correct on-/off-screen prediction and box IoU $\geq$ 0.5. At each level, we match predictions to ground truth with the Hungarian algorithm and report the F1 score. The final level, Grounding F1, is our headline metric. We call this benchmark AVATAR-300.

\paragraph{Results}

\cref{tab:joint} shows the results on our dense audio-visual grounding task. Our model substantially outperforms the next best baseline, nearly doubling the Grounding F1 of Gemini 3.1 Pro. More importantly, the gap in performance increases with each level of evaluation, demonstrating the difficulty of accurately predicting all components of our task. In particular, Gemini's F1 nearly halves from +What to +Where (58.4 to 31.2), showing that it struggles to link a sound to its location in the video. Our model also outperforms its teacher annotation pipeline at every level, which we discuss further in~\cref{sec:pipeline_comparison}.

\subsection{Sound Source Localization}
\label{sec:ssl}

\begin{table*}[t]
\centering
\setlength{\tabcolsep}{4pt}
\resizebox{\textwidth}{!}{%
\begin{tabular}{llccccccccccc}
\toprule
\multirow{2}{*}{Method} & \multirow{2}{*}{Size} & Overall & \multicolumn{5}{c}{Single-shot (REF$\uparrow$ / ASR$\uparrow$)} & \multicolumn{5}{c}{Multi-shot (REF$\uparrow$ / ASR$\uparrow$)} \\
\cmidrule(lr){4-8} \cmidrule(lr){9-13}
 & & (REF$\uparrow$ / ASR$\uparrow$) & All & $N=1$ & $N=2$ & $N\geq3$ & Overlap & All & $N=1$ & $N=2$ & $N\geq3$ & Overlap \\
\midrule
Gemini-2.5-Pro & -- & 63.6 / 74.8 & 54.2 / 66.6 & 62.3 / 71.1 & 59.4 / 66.7 & \textbf{43.8} / \textbf{62.6} & 52.8 / \underline{80.0} & 69.0 / 79.6 & 64.5 / 77.3 & \underline{75.6} / 81.7 & \underline{67.8} / 80.3 & \underline{55.4} / \textbf{68.0} \\
Gemini-3-Pro & -- & 63.1 / 71.0 & 51.8 / 59.8 & 61.2 / 62.0 & 56.6 / 61.1 & 40.5 / 56.5 & 56.3 / 68.6 & 69.7 / 77.5 & 70.5 / 80.7 & 71.6 / 77.0 & \textbf{68.5} / 76.8 & \textbf{57.2} / \underline{65.1} \\
\midrule
Qwen2.5-Omni~\cite{xu2025qwen25omni} & 7B & 26.1 / 37.1 & 26.4 / 36.8 & 38.6 / 48.8 & 24.6 / 33.0 & 18.9 / 31.5 & 10.2 / 28.6 & 25.9 / 37.1 & 35.0 / 45.7 & 27.7 / 37.3 & 18.4 / 32.1 & 11.3 / 14.6 \\
Qwen3-Omni-Instruct~\cite{xu2025qwen3omni} & 30B-A3B & 36.8 / 47.5 & 32.0 / 40.6 & 43.0 / 47.8 & 33.3 / 42.7 & 23.8 / 34.5 & 0.0 / 0.0 & 39.2 / 51.0 & 46.7 / 57.0 & 39.6 / 50.5 & 35.1 / 49.2 & 19.3 / 25.3 \\
AVoCaDO~\cite{chen2025avocado} & 7B & 38.7 / 51.7 & 33.9 / 45.4 & 48.7 / 54.4 & 30.6 / 41.3 & 27.0 / 42.6 & 28.6 / 51.1 & 41.4 / 55.3 & 39.4 / 52.1 & 43.5 / 53.1 & 41.8 / 60.7 & 31.9 / 38.3 \\
Qwen3-Omni-Captioner~\cite{xu2025qwen3omni} & 30B-A3B & 43.9 / 58.8 & 41.0 / 53.5 & 56.1 / 60.6 & 38.5 / 51.7 & 32.5 / 49.7 & 43.6 / 63.1 & 45.4 / 61.7 & 49.3 / 62.2 & 49.6 / 61.3 & 40.5 / 62.8 & 29.6 / 44.7 \\
DiaDem~\cite{chen2026diadem} & 7B & \underline{65.9} / \textbf{79.3} & \underline{57.2} / \textbf{70.3} & \underline{74.2} / \underline{79.1} & \underline{60.6} / \textbf{72.4} & 42.4 / \underline{62.2} & 55.7 / 68.3 & \underline{70.9} / \textbf{84.4} & \textbf{76.9} / \textbf{87.5} & 75.4 / \textbf{86.5} & 65.6 / \textbf{83.2} & 42.9 / 56.1 \\
\midrule
\color{teachergray}Annotation pipeline & \color{teachergray}1.1T-A82.6B & \color{teachergray}67.7 / 77.6 & \color{teachergray}56.1 / 66.9 & \color{teachergray}69.3 / 74.6 & \color{teachergray}59.9 / 67.9 & \color{teachergray}43.2 / 60.0 & \color{teachergray}62.8 / 80.8 & \color{teachergray}74.4 / 83.7 & \color{teachergray}80.7 / 88.2 & \color{teachergray}79.6 / 86.2 & \color{teachergray}68.8 / 81.6 & \color{teachergray}41.3 / 49.6 \\
\midrule
SoundingBoxes & 30B-A3B & \textbf{66.2} / \underline{78.4} & \textbf{57.5} / \underline{69.1} & 72.9 / \textbf{79.9} & \textbf{61.8} / \underline{70.5} & \underline{42.6} / 59.7 & \underline{61.2} / 79.3 & \textbf{71.2} / \underline{83.8} & \underline{76.2} / \underline{87.4} & \textbf{78.5} / \underline{86.4} & 64.7 / \underline{82.1} & 40.1 / 52.8 \\
\sbod{} & 30B-A3B & 63.4 / 77.6 & 56.8 / 68.3 & \textbf{75.0} / 78.4 & 58.8 / 67.9 & 41.3 / 60.7 & \textbf{74.0} / \textbf{82.6} & 67.3 / 83.0 & 72.6 / 85.4 & 74.2 / 86.1 & 60.3 / 81.3 & 40.0 / 54.7 \\
\bottomrule
\end{tabular}}
\caption{Results on DiaDemBench~\cite{chen2026diadem}. REF: speaker reference accuracy; ASR: utterance accuracy. $N$: number of speakers. Baseline numbers are taken from~\cite{chen2026diadem}. \sbod{} is trained without DPO, which mainly improves REF.}
\label{tab:diadem}
\end{table*}

\begin{figure*}[t]
  \centering
   \includegraphics[width=0.98\linewidth]{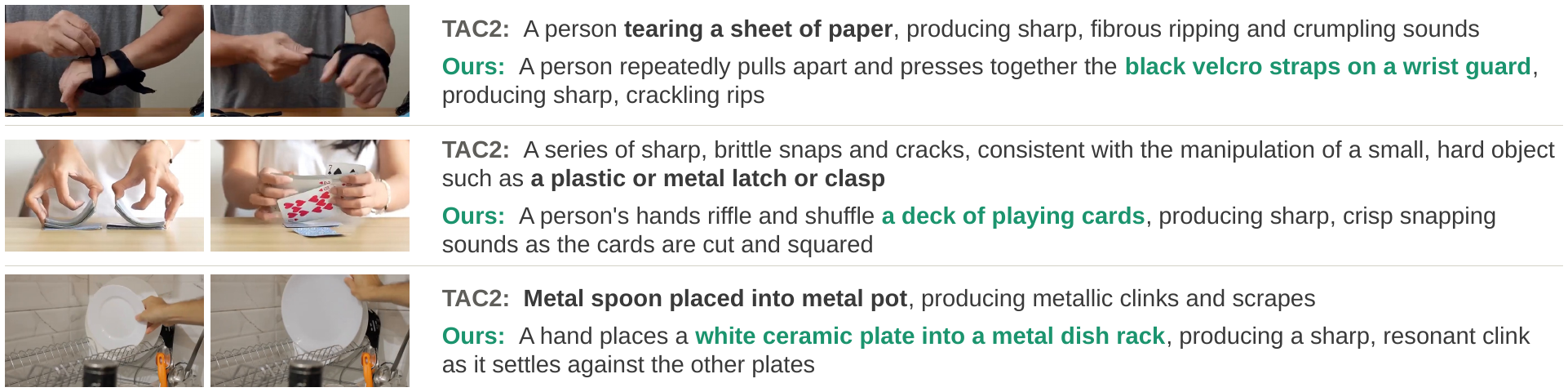}
   \vspace{-0.5em}
   \caption{Comparison of sound captions predicted by TAC2~\cite{bhosale2026tac2}, an audio-only model, versus our audio-visual model. While TAC2's captions are plausible, our model more accurately identifies the correct sound source and scenario, as depicted in the sample video frames.}
   \label{fig:caption}
\end{figure*}

Next, we evaluate on the full AVATAR~\cite{Choi_2025_ICCV} benchmark and report its standard metrics: CIoU and AUC for measuring the overlap between predicted and ground truth sound source locations, and pixel-level true negative (TN) rate for rejecting off-screen sounds. When evaluating on segmentation masks, we use SAM~3~\cite{carion2026sam3segmentconcepts} to generate mask predictions from the bounding boxes.

\paragraph{Baselines} We also compare our model against the self-supervised methods described in~\cref{sec:related_work}, whose heatmaps are thresholded to predict the locations of sound sources.

\paragraph{Results}

Localization results on AVATAR are reported in~\cref{tab:avatar}. In both mask- and box-based settings, SoundingBoxes substantially outperforms both self-supervised and omni-modal baselines at on-screen localization. It is unsurprising that self-supervised models perform the worst, with our model nearly tripling the performance of their best method, LAIP~\cite{malard2026unlocking}, on single-sound and doubling it on mixed-sound and multi-entity, since these methods are trained on less data and with fewer parameters. SoundingBoxes' gains over Gemini 3.1 Pro further demonstrate that limitations still exist for frontier models in this domain. However, our model has a lower off-screen TN rate than the baselines, and we found a trade-off between on-screen localization and off-screen rejection (\cref{sec:supp_tradeoff} in Supp.).

\subsection{Speaker Attribution \& Transcription}
\label{sec:diadem}

For speech, we evaluate on DiaDemBench~\cite{chen2026diadem}, which covers multi-speaker, multi-shot, off-screen, and overlapping speech scenarios. Models must transcribe all speech events, identify the unique speakers in a video, and match the transcripts to the speakers. Using the benchmark's official protocol, we report two F1 scores: REF for speaker attribution and ASR for transcription.

\paragraph{Baselines}

All baseline numbers are taken from~\cite{chen2026diadem}, including DiaDem, the previous state of the art, and omni-modal models finetuned for captioning. These models were only prompted with speaker attribution and transcription, while our model jointly predicts all other aspects of dense audio-visual grounding as well.

\paragraph{Results}

We report DiaDemBench results in~\cref{tab:diadem}. SoundingBoxes achieves the state of the art on overall REF and is second only to DiaDem on ASR. Unlike DiaDem, our model also grounds the speakers with bounding boxes and gives timestamps of the speech events. Additionally, our model beats Qwen3-Omni-Captioner, the model we finetune from, by 22.3 points on REF and 19.6 points on ASR, reflecting the usefulness of our framework.

\subsection{Sound Captioning Accuracy}
\label{sec:caption}

\begin{table}[t]
\centering
\footnotesize
\begin{tabular}{lcccc}
\toprule
 & & \multicolumn{3}{c}{Source Acc.} \\
\cmidrule(lr){3-5}
Method & Input & All$\uparrow$ & SFX$\uparrow$ & Music$\uparrow$ \\
\midrule
TAC2~\cite{bhosale2026tac2} & A & 60.2 & 56.7 & 62.6 \\
Gemini 3.1 Pro~\cite{gemini31pro} & A+V & \textbf{85.6} & 81.7 & \textbf{88.2} \\
Qwen3-Omni-Instruct~\cite{xu2025qwen3omni} & A+V & 26.0 & 35.6 & 19.3 \\
\midrule
\color{teachergray}Annotation pipeline$^\dagger$ & \color{teachergray}A+V & \color{teachergray}72.0 & \color{teachergray}76.9 & \color{teachergray}68.6 \\
\midrule
SoundingBoxes & A+V & 80.4 & \underline{85.6} & 76.7 \\
\sbod{} & A+V & \underline{82.1} & \textbf{87.5} & \underline{78.3} \\
\bottomrule
\end{tabular}
\caption{Sound captioning accuracy on AVATAR~\cite{Choi_2025_ICCV} (\%). GPT-5.4 judges whether each caption names the ground truth sound source. A: audio, V: video. $^\dagger$On AVATAR-500 (\cref{sec:supp_avatar500} in Supp.).}
\label{tab:caption_acc}
\end{table}

\cref{fig:caption} compares our model's sound captions to TAC2~\cite{bhosale2026tac2}, an audio-only model. It is often difficult to identify the source of a sound using audio alone, and although TAC2's descriptions are plausible, our audio-visual model uses both modalities to correctly identify the source. To measure this, we use the ground truth sound categories of all non-speech sources in AVATAR as reference. For each source, we take the best overlapping event from each model and a blind LLM judge (GPT-5.4) decides whether the corresponding caption names the correct source.

\paragraph{Results} Caption accuracy results are shown in~\cref{tab:caption_acc}. Our model outperforms TAC2 by 20.2 points overall, with the largest gain on sound effects, where the source is often ambiguous from audio alone. Compared to Gemini 3.1 Pro, our model is more accurate on sound effects while Gemini is stronger on music. Gemini's overall caption accuracy is higher than its +What score in~\cref{tab:joint} because caption accuracy ignores timing, while +What also requires the event to be correctly timestamped. Gemini often names sounds correctly but places them at the wrong time.

\subsection{Sound Event Timestamping}
\label{sec:timestamp}

\begin{table}[t]
\centering
\footnotesize
\begin{tabular}{lcc}
\toprule
Method & \makecell{GT Match Rate$\uparrow$\\(tIoU $\geq$ 0.5)} & \makecell{Matched\\Temporal IoU$\uparrow$} \\
\midrule
TAC2~\cite{bhosale2026tac2} & \textbf{75.8} & \textbf{91.7} \\
Gemini 3.1 Pro~\cite{gemini31pro} & 62.7 & 90.2 \\
Qwen3-Omni-Instruct~\cite{xu2025qwen3omni} & 22.8 & 89.6 \\
\midrule
\color{teachergray}Annotation pipeline & \color{teachergray}71.6 & \color{teachergray}90.7 \\
\midrule
SoundingBoxes & \underline{72.1} & 90.8 \\
\sbod{} & 71.9 & \underline{91.4} \\
\bottomrule
\end{tabular}
\caption{Sound event timestamping results on UnAV-100~\cite{geng2023dense} (\%). Predicted and ground truth time ranges are matched using the Hungarian algorithm on tIoU.}
\label{tab:timestamping}
\end{table}

We evaluate timestamping on the test set of UnAV-100~\cite{geng2023dense}, which is also sourced from VGGSound and annotated with sound event time ranges for 100 categories. Since our model predicts open-set captions while UnAV-100 has a closed set, we treat our predictions as a superset of UnAV-100's annotations and ignore class labels. Similar to~\cref{sec:dense_av}, we match predictions to ground truth using the Hungarian algorithm, except on individual time segments rather than whole events. We report GT match rate, the percentage of ground truth segments matched to a prediction, and the mean tIoU of matched segments. We also compare against TAC2~\cite{bhosale2026tac2} using its native prompt.

\paragraph{Results}

Timestamping results are shown in~\cref{tab:timestamping}. Gemini 3.1 Pro struggles at this task, with our model achieving a 9.4-point higher match rate. TAC2, however, beats our model by 3.7 points. Since our model was initialized from TAC2's weights for SFT, it is likely that some distributional shift occurred, moving from one optimized solely for audio-only captioning and timestamping to one that supports other audio-visual tasks as well.

\subsection{Comparison to Annotation Pipeline}
\label{sec:pipeline_comparison}

\begin{table}[t]
\centering
\footnotesize
\setlength{\tabcolsep}{3pt}
\begin{tabular}{@{}lllr@{}}
\toprule
Stage & Model & Params (total / active) & Calls \\
\midrule
Captioning   & TransNet V2~\cite{soucek2020transnetv2}           & 7.6M / 7.6M   & 1.0 \\
             & TAC2~\cite{bhosale2026tac2}                     & 32.1B / 4.9B  & 3.0 \\
AV Refine.   & AV diarizer                             & 31.7B / 4.5B  & 0.5 \\
             & MiMo-V2.6-Pro~\cite{mimov26}               & 1.0T / 42.0B  & 1.0 \\
Source ID.   & Qwen3.8-27B~\cite{qwen38}               & 27.4B / 27.4B & 1.0 \\
Localization & Qwen3.8-27B                             & (shared)      & 7.8 \\
             & LocateAnything-3B~\cite{wang2025locateanything} & 3.8B / 3.8B   & 20.4 \\
\cmidrule(l{0pt}r{0pt}){2-4}
             & \textbf{Total: 6 models}                & 1.1T / 82.6B  & 34.7 \\
\midrule
             & \textbf{SoundingBoxes}                  & 32.1B / 4.9B  & \textbf{1.0} \\
\bottomrule
\end{tabular}
\caption{Inference cost of our annotation pipeline vs.\ SoundingBoxes. Calls for certain stages scale with the number of sound events in a clip, so we report the average across the training set.}
\label{tab:cost}
\end{table}

Recall that SoundingBoxes is trained on labels generated by our annotation pipeline (\cref{sec:pipeline}). Since our model directly learns from the pipeline's outputs, it is unsurprising that the pipeline still outperforms SoundingBoxes on some individual tasks like speaker attribution (\cref{tab:diadem}). However, on the joint task, our model outperforms the pipeline at every level (\cref{tab:joint}). More importantly, the pipeline requires a much higher cost. \cref{tab:cost} shows the pipeline has six distinct models with 1.1T total and 82.6B active parameters and an average of 34.7 model calls per clip. Meanwhile, SoundingBoxes predicts all outputs in a single forward pass with 4.9B active parameters. This makes SoundingBoxes a practical alternative to the pipeline without sacrificing accuracy.

\subsection{Ablation Studies}

\begin{table}[t]
\centering
\footnotesize
\setlength{\tabcolsep}{2.5pt}
\begin{tabular}{lccccccc}
\toprule
 & \multicolumn{2}{c}{AVATAR} & \multicolumn{2}{c}{DiaDem} & \multicolumn{2}{c}{UnAV-100} & Caption \\
\cmidrule(lr){2-3} \cmidrule(lr){4-5} \cmidrule(lr){6-7} \cmidrule(lr){8-8}
SFT data & Grnd.$\uparrow$ & CIoU$\uparrow$ & REF$\uparrow$ & ASR$\uparrow$ & Match$\uparrow$ & tIoU$\uparrow$ & Acc.$\uparrow$ \\
\midrule
25k  & 53.2 & 66.0 & 58.5 & 76.0 & 70.9 & 91.0 & 80.2 \\
100k & 58.2 & 71.0 & 62.8 & 77.2 & 70.6 & 91.1 & 79.8 \\
400k & 57.2 & 73.1 & 63.7 & 77.2 & 71.5 & 90.9 & 79.9 \\
\quad + DPO & 60.8 & 72.6 & \textbf{66.2} & \textbf{78.4} & \textbf{72.1} & 90.8 & 80.4 \\
\midrule
400k (open) & \textbf{62.9} & \textbf{76.4} & 63.4 & 77.6 & 71.9 & \textbf{91.4} & \textbf{82.1} \\
\bottomrule
\end{tabular}
\caption{Ablation studies on training data scale and DPO. CIoU refers to the total CIoU on all AVATAR clips using SAM~3 masks. 400k (open): \sbod{}, trained with SFT only on publicly available videos.}
\label{tab:ablation}
\end{table}

\cref{tab:ablation} shows ablations on training data scale and DPO. Recall our full model was trained on 400K clips before applying DPO, represented by the last row. Grounding F1, sound source localization, and speaker attribution benefit the most from more training data. This makes sense since these tasks are new to TAC2, which our LoRA weights are initialized from. Meanwhile, the base model was already capable of timestamping and captioning, so its performance on those tasks was likely saturated already. However, Grounding F1 plateaus after 100K clips, and its final gain comes from DPO. Adding DPO benefits speaker attribution the most since REF was used as the preference signal, but it does not significantly hurt performance on the other tasks. Additionally, training our model one task at a time does not outperform joint training on that particular task (\cref{sec:supp_single_task} in Supp.), so predicting all tasks jointly comes at no cost.

\paragraph{Open training data} \sbod{} is trained with SFT only, so we compare it to SoundingBoxes before DPO in~\cref{tab:ablation}. With the same number of steps and amount of data, \sbod{} achieves a higher Grounding F1, localization CIoU, and caption accuracy, while being comparable on speaker attribution and timestamping. This is likely because the open data is closer in distribution to our benchmarks, which are also built from in-the-wild videos, and these videos tend to contain more sound sources, matching AVATAR's Mixed-sound and Multi-entity scenarios. Since DPO mainly improves speaker attribution, our final model remains stronger on DiaDemBench.
\section{Conclusion}
\label{sec:conclusion}

In this work, we introduced dense audio-visual grounding, which unifies several established audio-visual tasks into identifying what sounds occur in a video, when they occur, and where they are coming from. Using our annotation pipeline, we generated labels at scale to train SoundingBoxes, a single model that achieves the state of the art on sound source localization and speaker attribution while remaining competitive on timestamping and captioning. On a new joint benchmark, SoundingBoxes nearly doubles the Grounding F1 of Gemini 3.1 Pro and outperforms the annotation pipeline used to train it. Our results show that, as with LLMs, richly annotated data at scale can push the frontier of audio-visual understanding.
{
    \small
    \bibliographystyle{ieeenat_fullname}
    \bibliography{main}
}
\clearpage
\renewcommand{\topfraction}{0.9}
\renewcommand{\dbltopfraction}{0.9}
\renewcommand{\textfraction}{0.07}
\renewcommand{\floatpagefraction}{0.85}
\renewcommand{\dblfloatpagefraction}{0.85}
\maketitlesupplementary

The supplementary material is organized as follows.
\begin{itemize}\setlength{\itemsep}{0pt}\setlength{\parskip}{0pt}
\item \cref{sec:supp_single_task}: Training our model one task at a time vs.\ joint training.
\item \cref{sec:supp_tradeoff}: The trade-off between on-screen localization and off-screen rejection.
\item \cref{sec:supp_scene_cut}: Scene cut detection results.
\item \cref{sec:supp_avatar500}: SoundingBoxes vs.\ the annotation pipeline on the same AVATAR-500 clips.
\item \cref{sec:supp_joint}: How AVATAR-300 is built and annotated, the Grounding F1 metric and judge prompt, and additional results.
\item \cref{sec:supp_eval}: Evaluation protocols for the individual tasks.
\item \cref{sec:supp_impl}: Training and inference details, hyperparameters, the system prompt, and an example output.
\item \cref{sec:supp_open_data}: Dataset details for \sbod{}.
\item \cref{sec:supp_pipeline}: Each stage of the annotation pipeline.
\item \cref{sec:supp_pipeline_ablation}: Ablation on the pipeline's refinement stage.
\end{itemize}

\section{Single-Task Training}
\label{sec:supp_single_task}

In~\cref{tab:ablation}, we state that training our model one task at a time does not outperform joint training. For this ablation, we train our model on a single task: speech, timestamps, or boxes. Everything is kept the same as joint training, including the clips, input modes, requests, initialization, optimizer, schedule, batch size, and random seed. Only the target changes, keeping just that task's part of the output, and the system prompt describes that reduced output format.

\paragraph{Single-task models}
\begin{itemize}
\item \textbf{Speech}: the speaker registry and the speech events with their transcriptions and timestamps.
\item \textbf{Timestamps}: every sound event with its label, timestamps, and category.
\item \textbf{Boxes}: the boxes at the requested timestamps for each sound source, or no box if the source is off-screen. Since boxes at specific frames are only requested in time-query mode, this model is trained on time-query rows only. We compare it to a joint model trained on the same time-query rows for the same number of steps.
\end{itemize}

\paragraph{Results} We report results in~\cref{tab:supp_single_task}. All models here are SFT models without DPO. We evaluate on the full DiaDemBench, on 200 videos of UnAV-100, and on AVATAR-500. No single-task model outperforms the joint model on its own task. Speaker attribution and timestamping are on par, while the joint model is better at transcription (+1.7 ASR) and on-screen localization (+1.4 CIoU). This shows that predicting all tasks jointly comes at no cost to each task.

\begin{table}[t]
\centering
\footnotesize
\setlength{\tabcolsep}{3pt}
\resizebox{\columnwidth}{!}{%
\begin{tabular}{lccccccc}
\toprule
 & & \multicolumn{2}{c}{DiaDem} & \multicolumn{2}{c}{UnAV-100} & \multicolumn{2}{c}{AVATAR} \\
\cmidrule(lr){3-4} \cmidrule(lr){5-6} \cmidrule(lr){7-8}
Target & Steps & REF$\uparrow$ & ASR$\uparrow$ & Match$\uparrow$ & tIoU$\uparrow$ & CIoU$\uparrow$ & TN$\uparrow$ \\
\midrule
Joint & 20K & 63.7 & \textbf{77.2} & \textbf{71.8} & 90.4 & -- & -- \\
Speech only & 20K & \textbf{64.3} & 75.5 & -- & -- & -- & -- \\
Timestamps only & 20K & -- & -- & 71.7 & \textbf{90.8} & -- & -- \\
\midrule
Joint (time-query) & 6.7K & -- & -- & -- & -- & \textbf{69.0} & 89.0 \\
Boxes only & 6.7K & -- & -- & -- & -- & 67.6 & \textbf{90.3} \\
\bottomrule
\end{tabular}}
\caption{Joint vs.\ single-task training (\%). AVATAR reports on-screen CIoU and off-screen TN rate with SAM~3 masks on AVATAR-500.}
\label{tab:supp_single_task}
\end{table}

\section{On-screen Localization vs.\ Off-screen Rejection Trade-off}
\label{sec:supp_tradeoff}

In~\cref{tab:avatar}, SoundingBoxes outperforms the baselines at on-screen localization, but has a lower off-screen TN rate. We found that improving off-screen rejection comes at the cost of on-screen localization. To show this, we train our model with a second round of DPO that directly targets off-screen rejection.

\paragraph{Off-screen DPO} We construct training examples where a sound is off-screen by design. We take a training clip A and insert a 3--8s sound from a different clip B into A's audio, either by mixing it with A's audio or by replacing A's audio during that span. We only use pairs of clips where B's sound cannot come from anything visible in A, \ie they share no source class. For example, speech from B is only inserted into clips without visible people. Therefore, any box for B's sound is wrong. For 6K of these mixes, we sample eight rollouts from our 400K SFT model at temperature 1.0 in open or time-query mode and score each rollout with a rule-based reward that combines: 1) no boxes at B's times, 2) B's event is predicted as off-screen, 3) B's sound is captioned, and 4) the boxes for A's own sources are kept, compared to the model's prediction on A's original audio. The highest- and lowest-scoring rollouts of each mix form a pair, for 5,888 pairs in total. We then train with the same DPO recipe as in~\cref{sec:supp_impl} for 3K steps, starting from the 400K SFT model.

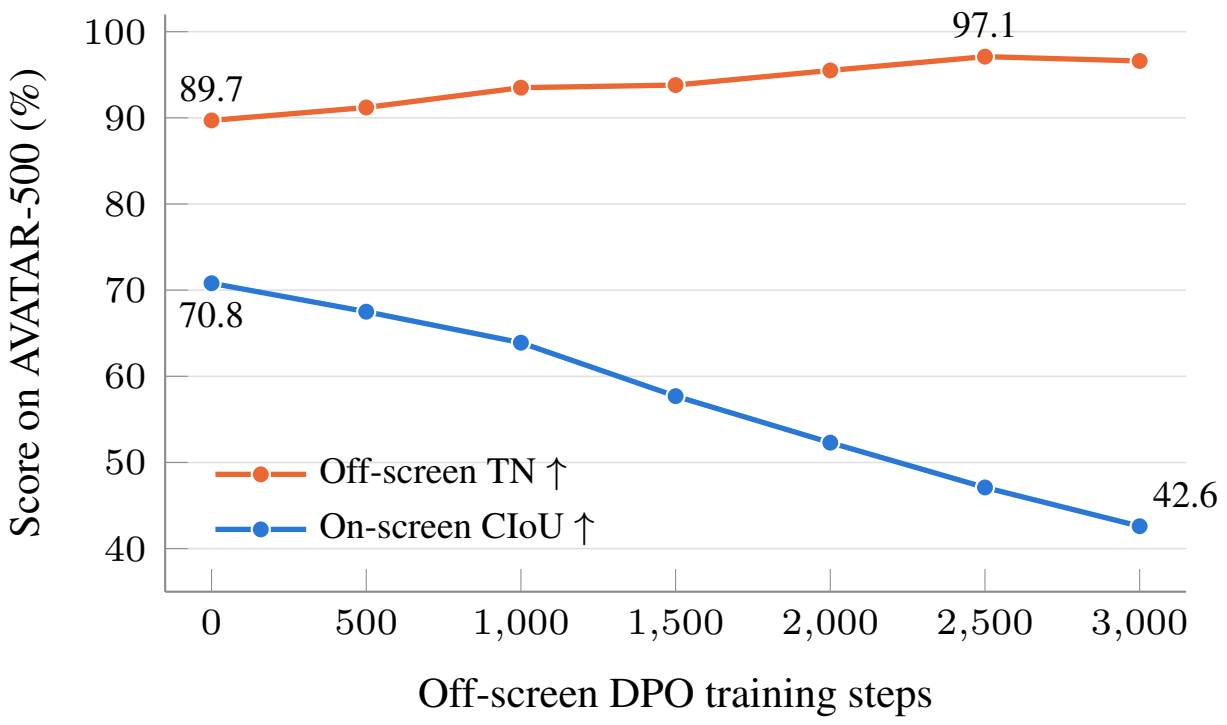
\begin{figure}[t]
\centering
\begin{tikzpicture}
\begin{axis}[
  width=\linewidth, height=5.4cm,
  xmin=-150, xmax=3150, ymin=35, ymax=102,
  xtick={0,500,1000,1500,2000,2500,3000},
  ytick={40,50,60,70,80,90,100},
  xlabel={Off-screen DPO training steps}, ylabel={Score on AVATAR-500 (\%)},
  label style={font=\footnotesize}, tick label style={font=\scriptsize},
  ymajorgrids, grid style={black!12, line width=0.3pt},
  axis line style={black!45}, tick style={black!45},
  axis x line*=bottom, axis y line*=left,
  legend style={font=\scriptsize, draw=none, fill=none, at={(0.03,0.04)}, anchor=south west},
  legend cell align=left, clip=false,
]
\addplot[color=plotorange, line width=1pt, mark=*, mark size=1.7pt,
  mark options={fill=plotorange, draw=white, line width=0.4pt}]
  coordinates {(0,89.7) (500,91.2) (1000,93.5) (1500,93.8) (2000,95.5) (2500,97.1) (3000,96.6)};
\addlegendentry{Off-screen TN $\uparrow$}
\addplot[color=plotblue, line width=1pt, mark=*, mark size=1.7pt,
  mark options={fill=plotblue, draw=white, line width=0.4pt}]
  coordinates {(0,70.8) (500,67.5) (1000,63.9) (1500,57.7) (2000,52.3) (2500,47.1) (3000,42.6)};
\addlegendentry{On-screen CIoU $\uparrow$}
\node[font=\scriptsize, anchor=south] at (axis cs:0,89.7) {89.7};
\node[font=\scriptsize, anchor=south] at (axis cs:2500,97.1) {97.1};
\node[font=\scriptsize, anchor=north] at (axis cs:0,70.8) {70.8};
\node[font=\scriptsize, anchor=south west, xshift=-1pt] at (axis cs:3000,42.6) {42.6};
\end{axis}
\end{tikzpicture}
\caption{On-screen localization vs.\ off-screen rejection on AVATAR-500 as off-screen DPO training progresses. Step 0 is the 400K SFT model. The off-screen TN rate rises from 89.7 to 97.1, while on-screen CIoU falls from 70.8 to 42.6. Our final model, which uses speaker attribution DPO instead, reaches 72.0 CIoU and 90.0 TN. Masks are generated from boxes with SAM~3, as in the mask evaluation of~\cref{tab:avatar}.}
\label{fig:supp_offscreen_dpo}
\end{figure}

\paragraph{Results} \cref{fig:supp_offscreen_dpo} shows AVATAR-500 results every 500 steps. Off-screen DPO raises the off-screen TN rate from 89.7 to 97.1, but on-screen CIoU drops by more than 20 points at the same time, and the drop continues with more training. We therefore do not use off-screen DPO in our final model. Our final model instead uses DPO on speaker attribution, which improves on-screen CIoU and the TN rate slightly. The single-task box model in~\cref{sec:supp_single_task} shows the same trade-off on a smaller scale, with a 1.3-point higher TN rate and 1.4-point lower on-screen CIoU than its joint counterpart.

\section{Scene Cut Detection}
\label{sec:supp_scene_cut}

\begin{table}[t]
\centering
\footnotesize
\begin{tabular}{lcc}
\toprule
Method & Shot F1$\uparrow$ & Shot tIoU$\uparrow$ \\
\midrule
\multicolumn{3}{l}{\textit{Proprietary models}} \\
Gemini 3.1 Pro~\cite{gemini31pro} & \underline{76.2} & 70.7 \\
Seed2.0~\cite{seed2026seed2} & 72.6 & \underline{72.6} \\
\midrule
\multicolumn{3}{l}{\textit{Open-source omnimodal models}} \\
Qwen3-Omni-Instruct~\cite{xu2025qwen3omni} & 50.0 & 67.9 \\
Qwen3-Omni-Captioner~\cite{xu2025qwen3omni} & 52.3 & 70.8 \\
\midrule
\color{teachergray}Annotation pipeline & \color{teachergray}82.9 & \color{teachergray}86.6 \\
\midrule
SoundingBoxes & \textbf{82.1} & \textbf{83.6} \\
\bottomrule
\end{tabular}
\caption{Shot segmentation results on OmniCapBench~\cite{yang2026omnicapbench} (\%). Metrics are calculated using the official benchmark evaluation procedure. Baseline numbers are taken from~\cite{yang2026omnicapbench}. \textcolor{teachergray}{Annotation pipeline}: TransNet V2~\cite{soucek2020transnetv2}, the scene cut detector of our pipeline, which we run ourselves.}
\label{tab:omnicap_shot}
\end{table}

Although scene cut detection is a vision-only task, understanding \textit{when} they occur is important for keeping track of sound sources that can go off-screen across shots. For example, S2's speech event in~\cref{fig:qualitative} starts on-screen and becomes off-screen after a cut. Thus, it is useful to explicitly model when these transitions may occur. We evaluate on OmniCapBench~\cite{yang2026omnicapbench}, which contains ground truth time ranges for video shots, which are simply the ranges that exist between scene cuts.

\paragraph{Baselines} We compare against proprietary and open-source models, with numbers taken from~\cite{yang2026omnicapbench}. Models are asked to predict the start/end time range of every shot in a video. Predicted and ground truth shots are greedily matched with a temporal IoU threshold of 0.3. The metrics, shot F1 and shot tIoU, measure the overlap. Since our model predicts scene cuts, we convert them to shots by using the predicted cuts as the boundaries before evaluating using the same official procedure. We also report TransNet V2~\cite{soucek2020transnetv2}, the scene cut detector in our annotation pipeline, in gray.

\paragraph{Results}

Results for shot segmentation, a proxy for evaluating our model's cut detection performance, are in~\cref{tab:omnicap_shot}. Our model outperforms both proprietary and open-source omni-modal models by 5.9 points on shot F1 and 11.0 points on shot tIoU compared to the next best model.

\section{Comparison to the Annotation Pipeline on AVATAR-500}
\label{sec:supp_avatar500}

In~\cref{tab:avatar,tab:caption_acc}, we report the annotation pipeline on AVATAR-500 (\cref{sec:supp_joint}), since MiMo-V2.6-Pro in our pipeline is no longer available to us and we could not run it on the full AVATAR benchmark. To compare SoundingBoxes with the pipeline on the same clips, we also evaluate SoundingBoxes on AVATAR-500.

\begin{table}[t]
\centering
\footnotesize
\setlength{\tabcolsep}{3pt}
\resizebox{\linewidth}{!}{%
\begin{tabular}{lccccccc}
\toprule
 & \multicolumn{2}{c}{Single-sound} & \multicolumn{2}{c}{Mixed-sound} & \multicolumn{2}{c}{Multi-entity} & Off-screen \\
\cmidrule(lr){2-3}\cmidrule(lr){4-5}\cmidrule(lr){6-7}\cmidrule(lr){8-8}
Method & CIoU$\uparrow$ & AUC$\uparrow$ & CIoU$\uparrow$ & AUC$\uparrow$ & CIoU$\uparrow$ & AUC$\uparrow$ & TN$\uparrow$ \\
\midrule
\multicolumn{8}{c}{\textit{Mask evaluation}} \\
\color{teachergray}Annotation pipeline & \color{teachergray}78.5 & \color{teachergray}78.6 & \color{teachergray}\textbf{70.5} & \color{teachergray}\textbf{70.7} & \color{teachergray}64.4 & \color{teachergray}65.0 & \color{teachergray}83.9 \\
SoundingBoxes & \textbf{82.3} & \textbf{82.3} & 64.3 & 64.5 & \textbf{65.1} & \textbf{65.7} & \textbf{90.0} \\
\midrule
\multicolumn{8}{c}{\textit{Box evaluation}} \\
\color{teachergray}Annotation pipeline & \color{teachergray}80.3 & \color{teachergray}80.0 & \color{teachergray}\textbf{67.6} & \color{teachergray}\textbf{67.4} & \color{teachergray}\textbf{67.3} & \color{teachergray}\textbf{67.5} & \color{teachergray}70.0 \\
SoundingBoxes & \textbf{80.4} & \textbf{80.4} & 64.9 & 65.1 & 64.1 & 64.5 & \textbf{80.1} \\
\bottomrule
\end{tabular}}
\caption{Sound source localization on AVATAR-500 (\%), with the same metrics as~\cref{tab:avatar}. Mask evaluation uses SAM~3.}
\label{tab:supp_a500_loc}
\end{table}

\begin{table}[t]
\centering
\footnotesize
\begin{tabular}{lccc}
\toprule
Method & All$\uparrow$ & SFX$\uparrow$ & Music$\uparrow$ \\
\midrule
Gemini 3.1 Pro~\cite{gemini31pro} & \textbf{80.0} & 72.4 & \textbf{85.2} \\
\midrule
\color{teachergray}Annotation pipeline & \color{teachergray}72.0 & \color{teachergray}76.9 & \color{teachergray}68.6 \\
\midrule
SoundingBoxes & 77.1 & \textbf{82.4} & 73.5 \\
\bottomrule
\end{tabular}
\caption{Sound captioning accuracy on AVATAR-500 (\%), judged as in~\cref{tab:caption_acc}.}
\label{tab:supp_a500_cap}
\end{table}

\paragraph{Results} \cref{tab:supp_a500_loc} shows that SoundingBoxes is better on Single-sound clips and at rejecting off-screen sources (90.0 vs.\ 83.9 TN with masks, 80.1 vs.\ 70.0 with boxes), while the pipeline is better on Mixed-sound clips (70.5 vs.\ 64.3 CIoU with masks). On Multi-entity clips, the two are close with masks, and the pipeline is better with boxes. For captioning, \cref{tab:supp_a500_cap} shows that SoundingBoxes names the correct source more often than the pipeline (77.1 vs.\ 72.0), with the largest gap on sound effects (82.4 vs.\ 76.9). Gemini 3.1 Pro has the highest overall accuracy on AVATAR-500, as on the full benchmark.

\section{Dense Audio-Visual Grounding Benchmark}
\label{sec:supp_joint}

\begin{figure*}[t]
\centering
\begin{promptbox}{LLM judge prompt (Grounding F1 +What and captioning accuracy)}
\footnotesize\raggedright
You are grading a sound captioning system on SOUND-SOURCE IDENTIFICATION. Each numbered item is a separate, independent case: a REFERENCE sound (ground truth for what produces it) and the ONE caption the system wrote for that time span. Judge every item on its own; the items are unrelated to each other. Decide whether the caption identifies the SOURCE of the reference sound: what object / agent / instrument produces it and, for actions, the action.

\smallskip
\textbf{Labels:}
\begin{itemize}\setlength{\itemsep}{1pt}\setlength{\parskip}{0pt}
\item \litb{"correct"}: the caption names the reference source: same object/instrument/agent, a synonym, a more specific version, or a correct broader category that still identifies it (e.g. ``motorbike engine'' for Motorcycle, ``bowed string instrument'' for Violin). Ignore wording, extra details, timing, visual details, and other sounds mentioned.
\item \litb{"wrong-plausible"}: the caption names a DIFFERENT source that sounds similar and a listener could confuse from audio (e.g. ``power drill'' for an electric shaver, ``footsteps'' for hoof clip-clop, ``trumpet'' for trombone).
\item \litb{"wrong-implausible"}: the caption names a different source that is unrelated / acoustically implausible (e.g. ``birdsong'' for a chainsaw).
\item \litb{"no-source-named"}: the caption only describes the sound acoustically (e.g. ``sharp metallic clicks'', ``a steady whirring'', ``low hum'', ``upbeat instrumental music'') without naming what produces it.
\end{itemize}
References are AudioSet-style category labels of the sounding objects (fixed taxonomy), annotated on sampled frames; `Train' covers train engine/wheels/horn; an instrument label covers that instrument's music (a caption of an ensemble is correct if it names the instrument).

\smallskip
\begin{alltt}
\textbf{1. REFERENCE:} \textit{\{category\}}
   \textbf{CAPTION:} \textit{\{caption\}}
\end{alltt}
\textbf{Reply with JSON only:} \lit{\{"items": [\{"id": <item number>, "label": "<label>", "note": "<max 8 words>"\}]\}}
\end{promptbox}
\caption{Prompt for the GPT-5.4 judge used in Grounding F1 (+What) and captioning accuracy. Line breaks and typesetting are added for readability. Placeholders are shown in italics.}
\label{fig:supp_judge_prompt}
\end{figure*}

Here we describe the benchmark from~\cref{sec:dense_av} in detail. We refer to it as AVATAR-300.

\subsection{Clips}

AVATAR~\cite{Choi_2025_ICCV} groups its clips into four scenarios: Single-sound, Mixed-sound, Multi-entity, and Off-screen. We first form AVATAR-500, a subset of 500 clips with 125 clips per scenario, which we also use for the analyses in~\cref{sec:supp_tradeoff,sec:supp_single_task}. From AVATAR-500, we select 300 clips with 75 clips per scenario. A clip that belongs to several scenarios is assigned to its rarest one. All clips are about 10s long. \cref{tab:supp_joint_stats} shows the statistics of the benchmark.

\begin{table}[t]
\centering
\footnotesize
\begin{tabular}{lcccc}
\toprule
Scenario & Clips & Sources & \makecell{Speech\\sources} & \makecell{Annotated\\frames} \\
\midrule
Single-sound & 75 & 80 & 10 & 362 \\
Mixed-sound & 75 & 129 & 20 & 368 \\
Multi-entity & 75 & 93 & 29 & 368 \\
Off-screen & 75 & 126 & 54 & 360 \\
\midrule
Total & 300 & 428 & 113 & 1,458 \\
\bottomrule
\end{tabular}
\caption{Statistics of AVATAR-300. Speech sources include singing.}
\label{tab:supp_joint_stats}
\end{table}

\subsection{Ground Truth}

\paragraph{From AVATAR} We keep AVATAR's annotations of \textit{what} and \textit{where}. Each source is one of AVATAR's annotated sound categories in the clip. If several instances of the same category make sound together (e.g. four French horns), they form one source and their boxes are combined. For \textit{where}, we convert AVATAR's segmentation masks into tight bounding boxes on each annotated frame, and we use AVATAR's off-screen labels as is.

\paragraph{New time annotations} For \textit{when}, we annotate the time windows in which each source is audible, at a resolution of 0.1s. A window ends when the sound pauses for more than 0.5s. To make annotation faster, the windows are first pre-filled from our annotation pipeline's predicted timestamps when a pipeline event can be linked to the source, and the annotator then corrects them. Our annotation tool shows the video, a log-mel spectrogram of the audio, one timeline per source, and AVATAR's boxes on the annotated frames.

\paragraph{Ignore regions} AVATAR only annotates the sources of its categories, so a clip can contain other audible sounds, such as a backing track or background chatter. The annotator marks these as ignore regions (47 regions in 34 clips). A prediction for one of these sounds is correct but has no matching source, so we do not count it as a false positive. Ignore regions are only used for precision.

\paragraph{Effect of pre-filling} To measure the effect of pre-filling, we re-labeled 40 clips (10 per scenario, 55 sources) from scratch without pre-fill. The two sets of windows agree closely, with a mean tIoU of 0.92. \cref{tab:supp_prefill} shows that Grounding F1 barely changes between the two sets of labels and the ranking of all methods is the same.

\begin{table}[t]
\centering
\footnotesize
\begin{tabular}{lcc}
\toprule
Method & With pre-fill & Without pre-fill \\
\midrule
Gemini 3.1 Pro~\cite{gemini31pro} & 36.7 & 35.0 \\
Qwen3-Omni-Instruct~\cite{xu2025qwen3omni} & 1.4 & 1.4 \\
\midrule
\color{teachergray}Annotation pipeline & \color{teachergray}64.9 & \color{teachergray}63.7 \\
\midrule
SoundingBoxes & \textbf{62.4} & \textbf{62.4} \\
\bottomrule
\end{tabular}
\caption{Grounding F1 on 40 clips labeled with and without pre-filled time windows (\%).}
\label{tab:supp_prefill}
\end{table}

\subsection{Predictions}

All models are run in time-query mode, where the requested timestamps are AVATAR's annotated frames (frame index divided by the frame rate, rounded to 0.1s). Each non-speech event in a prediction is one predicted source, with the union of its time windows. Each predicted speaker is also one predicted source, covering all of that speaker's utterances, and its caption is the speaker description (e.g. ``speech by an adult man with short dark hair...''). The annotation pipeline predicts boxes on its own frames instead of the annotated frames, so we propagate each event's boxes to the annotated frames with the SAM~3~\cite{carion2026sam3segmentconcepts} video tracker.

\subsection{Metric}

\paragraph{Levels} For each clip, a predicted source and a ground truth source are a valid match at a level if they meet every criterion up to that level:
\begin{itemize}
\item \textbf{When}: the tIoU between the union of the predicted windows and the union of the ground truth windows is at least $\tau_t$.
\item \textbf{+What}: the LLM judge (GPT-5.4) decides that the predicted caption names the ground truth source.
\item \textbf{+Where}: at every annotated frame inside the ground truth windows, the predicted on-/off-screen state is correct, i.e. no box where AVATAR marks the source as off-screen and a box where it is on-screen. Additionally, the mean IoU between the union of the predicted boxes and the union of the ground truth boxes over on-screen frames must be at least $\tau_{box}$.
\end{itemize}
We use $\tau_t = 0.5$ and $\tau_{box} = 0.5$ unless noted otherwise.

\paragraph{Matching} At each level, we match predicted and ground truth sources one-to-one with the Hungarian algorithm, using only the pairs that are valid at that level. The matching maximizes the number of matches and breaks ties by the total tIoU. We rerun the matching at every level so that a prediction is never paired with a ground truth source based on timing alone and then penalized for describing a different sound.

\paragraph{Granularity merge} AVATAR groups sources by category, while a model may describe the same source in finer detail, for example as two male speakers or as ``dog barks'' and ``dog growls''. Before matching, we assign every predicted source to the ground truth source that the judge says it names, among the ones it overlaps in time. All predicted sources assigned to the same ground truth source are merged into one, with the union of their windows and boxes. The merged source must still pass every level as a whole, so a merge cannot turn incorrect pieces into a match.

\paragraph{Score} At each level, we pool the matches over all clips and compute
\begin{equation}
F_1 = \frac{2\sum TP}{\sum |P| + \sum |G|},
\end{equation}
where $TP$ is the number of matches, $|G|$ is the number of ground truth sources, and $|P|$ is the number of predicted sources. An unmatched prediction that is at least 80\% inside an ignore region is not counted in $|P|$. Grounding F1 is the F1 score at the +Where level.

\paragraph{LLM judge} The judge sees one ground truth category and one predicted caption per call, with no timing information, and labels the caption as correct, wrong-plausible, wrong-implausible, or no-source-named. Only ``correct'' passes. We use GPT-5.4 at temperature 0 and the prompt in~\cref{fig:supp_judge_prompt}, which is the same prompt we use for captioning accuracy (\cref{sec:caption}).

\subsection{Additional Results}

\cref{tab:supp_joint_more} reports Grounding F1 under different settings. SoundingBoxes ranks first at every temporal threshold and at stricter box thresholds, and the ranking does not depend on the granularity merge. \cref{tab:supp_joint_scenario} breaks down Grounding F1 by scenario and by speech vs.\ non-speech sources. SoundingBoxes ranks first in every scenario. The largest gap to Gemini 3.1 Pro is on speech sources (81.7 vs.\ 27.3).

\begin{table}[t]
\centering
\footnotesize
\setlength{\tabcolsep}{3pt}
\begin{tabular}{lcccc}
\toprule
Method & \makecell{Mean\\over $\tau_t$} & \makecell{$\tau_{box}$\\0.7} & \makecell{$\tau_{box}$\\0.5:0.95} & \makecell{Without\\merge} \\
\midrule
Gemini 3.1 Pro~\cite{gemini31pro} & 30.6 & 19.1 & 17.4 & 29.1 \\
Qwen3-Omni-Instruct~\cite{xu2025qwen3omni} & 2.7 & 2.3 & 2.0 & 2.4 \\
\midrule
\color{teachergray}Annotation pipeline & \color{teachergray}56.5 & \color{teachergray}51.4 & \color{teachergray}48.8 & \color{teachergray}53.3 \\
\midrule
SoundingBoxes & \textbf{59.7} & \textbf{55.8} & \textbf{48.8} & \textbf{57.5} \\
\bottomrule
\end{tabular}
\caption{Grounding F1 on AVATAR-300 under different settings (\%). Mean over $\tau_t$: average over $\tau_t \in \{0.3, 0.5, 0.7\}$. $\tau_{box}$ 0.5:0.95: average over $\tau_{box} \in \{0.5, 0.55, \dots, 0.95\}$. Without merge: no granularity merge.}
\label{tab:supp_joint_more}
\end{table}

\begin{table*}[t]
\centering
\footnotesize
\begin{tabular}{lcccccc}
\toprule
Method & Single-sound & Mixed-sound & Multi-entity & Off-screen & Speech & Non-speech \\
\midrule
Gemini 3.1 Pro~\cite{gemini31pro} & 53.5 & 28.9 & 27.6 & 22.4 & 27.3 & 32.7 \\
Qwen3-Omni-Instruct~\cite{xu2025qwen3omni} & 5.3 & 1.4 & 5.9 & 1.5 & 10.9 & 1.2 \\
\midrule
\color{teachergray}Annotation pipeline & \color{teachergray}79.3 & \color{teachergray}48.5 & \color{teachergray}53.4 & \color{teachergray}52.0 & \color{teachergray}74.5 & \color{teachergray}50.5 \\
\midrule
SoundingBoxes & \textbf{80.2} & \textbf{50.9} & \textbf{61.0} & \textbf{56.4} & \textbf{81.7} & \textbf{53.6} \\
\bottomrule
\end{tabular}
\caption{Grounding F1 on AVATAR-300 by scenario and by source type (\%).}
\label{tab:supp_joint_scenario}
\end{table*}

\section{Evaluation Details}
\label{sec:supp_eval}

\begin{figure*}[t]
\centering
\begin{promptbox}{System prompt (all tasks and input modes)}
\footnotesize\raggedright
You are a helpful assistant that watches video and listens to audio. Answer on one line with four tagged parts in this order: \lit{<overview>...</overview> <speakers>...</speakers> <shot\_cuts>...</shot\_cuts> <events>...</events>}.

\begin{itemize}\setlength{\itemsep}{1pt}\setlength{\parskip}{0pt}\setlength{\leftmargin}{1.2em}
\item \litb{<overview>}: a short summary of what is seen and heard, referring to speakers by id (S1, S2, ...).
\item \litb{<speakers>}: one \lit{<speaker id='S<n>'>description</speaker>} per person who speaks, numbered in order of first utterance, describing their appearance (if visible) and voice; empty if no one speaks.
\item \litb{<shot\_cuts>}: the times of all camera cuts, in time order, separated by commas; empty if none.
\item \litb{<events>}: each distinct sound event as a sentence \lit{<label> from <start>s to <end>s, at <t>s \{"bbox\_2d": [x1,y1,x2,y2]\}, at <t>s \{...\} [<category>].}, in order of first start time. For speech, \lit{<label>} is the speaker id (\lit{S<n>}), and each utterance's words go right before its time range as \lit{<speech lang='CODE'>...</speech>} (ISO language code); all of a speaker's utterances belong to one event. For other sounds, \lit{<label>} briefly describes the sound and its source. A sound that recurs gets one \lit{<label>}, one \lit{from ... to ...} clause per time range separated by periods, and a single \lit{[<category>]} at the end. Split a time range at each shot cut inside it, continuing with \lit{; to <end>s}, e.g. \lit{from 2.50s to 6.20s, at 4.40s \{...\}; to 9.80s, at 8.00s \{...\}}. In each part where the source is visible, give its box at up to three timestamps inside that part: \lit{bbox\_2d} is the source at that exact frame, as integers x1,y1,x2,y2 on a 0-1000 grid (left, top, right, bottom); list boxes of several sources at the same time together. Give no box where the source is not visible.
\end{itemize}

Write all times with two decimals, rounded to the nearest 0.1s. \lit{<category>} is one of \lit{[speech]}, \lit{[music]}, \lit{[sfx]}, or \lit{[background]}.

\smallskip
If the user adds \litb{<requested\_box\_timestamps>...</requested\_box\_timestamps>}, give boxes only at those exact timestamps where a source is visible, and no other box timestamps; still write everything else in full.

\smallskip
If the user adds \litb{<audio\_captions>} with \lit{<audio\_caption>QUERY</audio\_caption>} entries, write the full overview, speakers and shot cuts, but include only matching events and utterances in \lit{<events>}: a sound description matches every event with that description; a speaker description from \lit{<speakers>} matches all of that speaker's utterances; a transcript matches every utterance with that transcript and language; a speaker description plus one \lit{<speech ...>} tag matches only that speaker's utterances with that transcript. Give each match in full, with all its time ranges, parts and boxes.
\end{promptbox}
\caption{The system prompt used by SoundingBoxes for every task and input mode. Gemini 3.1 Pro and Qwen3-Omni-Instruct receive the same system prompt. Line breaks and typesetting are added for readability, and literal strings that the prompt quotes with backticks are shown in monospace.}
\label{fig:supp_system_prompt}
\end{figure*}

\begin{figure*}[t]
\centering
\begin{promptbox}{Example output (open mode)}
\scriptsize
\begin{alltt}
\tgb{<overview>}The clip intercuts between a high-tech control room, a dark industrial interior, and an outdoor rooftop.
  In the control room, a man with glasses (S1) sits at a console, speaking urgently. ...\tgb{</overview>}
\tgb{<speakers>}
  \tg{<speaker id='S1'>}An adult male with short brown hair, wearing glasses and a blue jacket; his voice has a medium
    pitch and a somewhat exasperated tone\tg{</speaker>}
  \tg{<speaker id='S2'>}An adult male with short brown hair, wearing a red patterned shirt and a mechanical eye;
    his voice has a medium-low pitch and a slightly raspy timbre\tg{</speaker>}
  \tg{<speaker id='S3'>}An adult male voice heard over a radio, with a medium pitch and an urgent, shouting
    delivery\tg{</speaker>}
\tgb{</speakers>}
\tgb{<shot_cuts>}0.50s, 7.10s, 9.50s, 13.10s\tgb{</shot_cuts>}
\tgb{<events>}
  Low ominous drone with metallic resonance filling the space from 0.00s to 0.50s; to 7.10s; to 9.50s; to 13.10s;
    to 16.00s \tg{[background]}.
  \textbf{S1} \tg{<speech lang='en'>}Not my fault.\tg{</speech>} from 1.00s to 1.70s, at 1.00s \{"bbox_2d": [465,0,845,998]\},
    at 1.40s \{"bbox_2d": [484,0,873,998]\}, at 1.70s \{"bbox_2d": [484,0,885,998]\}.
    \tg{<speech lang='en'>}This time.\tg{</speech>} from 4.10s to 4.50s, at 4.10s \{"bbox_2d": [381,0,771,998]\},
    at 4.30s \{"bbox_2d": [412,0,798,998]\}, at 4.50s \{"bbox_2d": [434,0,824,998]\} \tg{[speech]}.
  Deep rumbling roar swelling into a massive explosion with metallic resonance from 5.00s to 7.10s;
    to 8.60s \tg{[sfx]}.
  \textbf{S2} \tg{<speech lang='en'>}Quiet on set.\tg{</speech>} from 10.20s to 11.20s, at 10.20s \{"bbox_2d": [369,17,998,998]\},
    at 10.70s \{"bbox_2d": [423,17,998,998]\}, at 11.20s \{"bbox_2d": [428,33,998,998]\} \tg{[speech]}.
  \textbf{S3} \tg{<speech lang='en'>}Run out of time,\tg{</speech>} from 11.90s to 12.40s.
    \tg{<speech lang='en'>}run out of time!\tg{</speech>} from 12.40s to 13.10s \tg{[speech]}.
  A person in dark tactical gear fires a large machine gun, producing rapid, sharp metallic bursts with a bright,
    percussive crack from 13.10s to 16.00s, at 13.10s \{"bbox_2d": [516,450,723,819]\},
    at 14.60s \{"bbox_2d": [492,415,697,819]\}, at 16.00s \{"bbox_2d": [531,538,658,819]\} \tg{[sfx]}.
  ...
\tgb{</events>}
\end{alltt}
\end{promptbox}
\caption{Example open-mode output of SoundingBoxes on the clip shown in the bottom row of~\cref{fig:qualitative} (shortened with ``...''). The model writes everything on one line; we add line breaks, indentation, \textcolor{tagcolor}{color} for tags and categories, and bold for the four parts and speaker ids for readability. The explosion is off-screen, so it has no boxes, and the voice of S3 comes over a radio, so S3 has no boxes either.}
\label{fig:supp_output}
\end{figure*}

\paragraph{Sound source localization} We evaluate on all 5,000 AVATAR clips with 24,266 annotated frames. Models are run in time-query mode with the annotated frames as the requested timestamps, the same request as AVATAR-300. For mask evaluation, every predicted box at an annotated frame prompts SAM~3 on that frame at 640$\times$360, and the resulting masks are combined. A frame without a predicted box gets an empty mask. We then score the masks with the official AVATAR evaluation code. For box evaluation, we fill the predicted boxes and compare them with the ground truth boxes, the tight boxes of AVATAR's masks, using the same metrics.

\paragraph{Speaker attribution and transcription} We follow the official DiaDemBench protocol on the full benchmark. Our model is run in open mode, and we score its speakers and transcriptions.

\paragraph{Sound event timestamping} UnAV-100 videos are longer than our training clips, so we cut each test video into 10s windows with a stride of 8s, aligning the last window to the end of the video. This gives 11,917 windows from the 2,167 test videos. For each window, the ground truth segments are clipped to the window, overlapping segments of the same class are merged, and segments shorter than 0.3s are dropped. Models are run in open mode on each window. An event in our output can contain several time windows, \eg one for each utterance of a speaker, while UnAV-100 annotates continuous segments. We therefore merge the windows of each predicted event when the gap between them is less than 2s. We then match predicted and ground truth segments in each window with the Hungarian algorithm on tIoU, ignoring class labels, and count a ground truth segment as matched if its tIoU is at least 0.5.

\paragraph{Sound captioning accuracy} We use every non-speech source in AVATAR as a unit, \ie one per sound category per clip, which gives 5,123 units (2,090 sound effects and 3,033 music) in 4,484 clips. Speech and vocal music such as singing are excluded. For each unit, we take one non-speech event from each model's prediction: the event that covers the most annotated frames of the unit (with a 0.5s margin), preferring non-background events and then the longest overlap. If a model has no such event, the unit counts as wrong. The judge sees each caption alone, with the prompt in~\cref{fig:supp_judge_prompt}.

\section{Implementation Details}
\label{sec:supp_impl}

\paragraph{Model} We finetune Qwen3-Omni-30B-A3B-Captioner~\cite{xu2025qwen3omni} with LoRA~\cite{hu2022lora} on the query, key, value, and output projections of every attention layer in the language model. The audio encoder, vision encoder, and the rest of the language model are frozen. The LoRA weights are initialized from the TAC2~\cite{bhosale2026tac2} adapter, so we keep its rank and scaling. Hyperparameters for SFT and DPO are listed in~\cref{tab:supp_hparams}.

\paragraph{Inputs} Videos are sampled at 5 FPS and resized to 288$\times$512, and audio is sampled at 16 kHz. Training clips are up to 30s long.

\paragraph{Training data} Each training row is drawn from one of the three input modes (\cref{sec:training}) with equal probability. In time-query mode, the requested timestamps are sampled from the annotated frames of the clip, and half of the requests ask for five to eight frames of a single sound event, which matches the AVATAR setting where several frames of the same source are annotated. Requested timestamps where no source is visible are also included, so the model learns to answer them without a box. In caption-query mode, the query is a sound caption, a speaker description, or a transcript taken from the clip's annotation.

\begin{table}[t]
\centering
\footnotesize
\setlength{\tabcolsep}{4pt}
\begin{tabular}{lcc}
\toprule
\multicolumn{3}{l}{\textit{Shared by SFT and DPO}} \\
\midrule
LoRA rank / alpha / dropout & \multicolumn{2}{c}{512 / 32 / 0.05} \\
Optimizer & \multicolumn{2}{c}{AdamW} \\
$(\beta_1, \beta_2)$ / weight decay & \multicolumn{2}{c}{(0.9, 0.95) / 0} \\
Schedule & \multicolumn{2}{c}{Cosine decay to 1e-6} \\
Gradient clipping & \multicolumn{2}{c}{1.0} \\
Precision & \multicolumn{2}{c}{bfloat16} \\
\midrule
\textit{Stage-specific} & SFT & DPO \\
\midrule
Peak learning rate & 5e-4 & 5e-6 \\
Warmup steps & 100 & 25 \\
Batch per step & 32 clips & 4 pairs + 4 clips \\
Steps & 20K & 1.5K \\
DPO $\beta$ & -- & 0.1 \\
\bottomrule
\end{tabular}
\caption{Training hyperparameters.}
\label{tab:supp_hparams}
\end{table}

\paragraph{Output format} Our model writes its prediction as a single line of text with four tagged parts: an overview of the video, a speaker registry, the scene cut timestamps, and the list of sound events. Every event ends with one of four categories: speech, music, sound effects (sfx), or background. Boxes are written as integer coordinates on a 0--1000 grid. The full system prompt is shown in~\cref{fig:supp_system_prompt} and an example output is shown in~\cref{fig:supp_output}. Every task and every input mode uses this same system prompt, and the mode only changes the user turn. In time-query mode, the user lists the requested timestamps inside \texttt{<requested\_box\_timestamps>} tags, and in caption-query mode, the user writes each query inside \texttt{<audio\_caption>} tags.

\paragraph{DPO} For speaker attribution DPO (\cref{sec:training}), we mine clips with at least two speakers and sample eight rollouts per clip at temperature 1.0. The chosen rollout is the one with the highest REF, and the rejected rollout is the one with the lowest REF, as long as it is at least 0.2 lower than the chosen one. To avoid trading transcription for attribution, the chosen rollout's ASR may not be more than 0.05 lower than the rejected one's. We keep up to two pairs per clip, for 8,161 pairs in total. At each step, half of the GPUs take one DPO pair each and the other half take one SFT clip each from our training set. The loss is the sum of the SFT loss, the DPO loss, and 0.2 times the cross-entropy of the chosen rollout. The reference model is the SFT model, which is also the starting point.

\paragraph{Inference} All evaluations use greedy decoding with a maximum of 5,000 new tokens. Outputs are parsed with the same parser for every model. If an output is cut off, we keep the events that were completed.

\paragraph{Baselines} Gemini 3.1 Pro and Qwen3-Omni-Instruct receive the same system prompt and requests as our model. For Gemini, we only reword the box coordinate order to its native format and map its boxes back before scoring. TAC2 is prompted with its native prompt.

\section{Open Training Data}
\label{sec:supp_open_data}

\sbod{} is trained on 400K publicly available videos from eight datasets, listed in~\cref{tab:supp_open_data}. We label every video with the same annotation pipeline as the training data of SoundingBoxes (\cref{sec:pipeline}) and remove any videos that appear in our evaluation benchmarks. For UnAV-100, we only use videos from its training split.

\begin{table}[t]
\centering
\footnotesize
\begin{tabular}{lc}
\toprule
Dataset & Share of clips (\%) \\
\midrule
Kinetics-700~\cite{carreira2022short} & 36.1 \\
YFCC100M~\cite{thomee2016yfcc100m} & 31.5 \\
VGGSound~\cite{Chen2020vggsound} & 19.0 \\
FineVideo~\cite{Farre2024FineVideo} & 7.1 \\
AudioSet~\cite{gemmeke2017audioset} & 3.9 \\
Charades~\cite{sigurdsson2016charades} & 1.4 \\
UnAV-100~\cite{geng2023dense} & 0.9 \\
AVA~\cite{gu2018ava} & 0.2 \\
\bottomrule
\end{tabular}
\caption{Sources of the 400K training videos of \sbod{}.}
\label{tab:supp_open_data}
\end{table}

\section{Annotation Pipeline Details}
\label{sec:supp_pipeline}

Here we describe each stage of our annotation pipeline (\cref{sec:pipeline}) in more detail, following the order in~\cref{fig:pipeline}.

\paragraph{Initial caption generation} TAC2~\cite{bhosale2026tac2} runs three passes over the audio of a clip. The first pass transcribes the speech. The second pass diarizes the speech from audio, splitting the transcript into utterances with timestamps and speaker labels. The third pass captions every sound event in the clip with its timestamps, using the outputs of the first two passes as context. The first pass uses the base Qwen3-Omni-30B-A3B-Captioner~\cite{xu2025qwen3omni}, and the other two passes use the TAC2 adapter. Each caption ends with one of four categories: speech, music, sound effects, or background. For scene cuts, TransNet V2~\cite{soucek2020transnetv2} predicts a transition probability for every frame, and we place a cut wherever it exceeds 0.5. We do not enforce a minimum shot length. Frames inside a gradual transition, such as a fade, form their own short segment.

\paragraph{Audio-visual diarization} The diarizer receives the video at 512p and 2 FPS with its audio track, along with the transcriptions and timestamps of the speech events from the first stage. It returns a speaker registry and assigns every utterance to one of its speakers. Each speaker in the registry has an id (S1, S2, ...) and a description. If the speaker is visible in the clip, the description covers both their appearance and their voice. Otherwise, it only describes the voice. The diarizer is only run on clips that contain speech.

\paragraph{Non-speech refinement} MiMo-V2.6-Pro~\cite{mimov26} refines the sound events of a clip in a single call. It receives the full audio of the clip, video frames at 2 FPS that are each labeled with their timestamp, and the events from the first stage. It returns a decision for every event: keep it, rewrite its caption, edit its timestamps, split it into several events, or remove it. When editing timestamps, MiMo can shorten a window, drop the windows where the sound is not heard, or split a window between different sources, as long as the new windows stay inside the original windows from TAC2. Every removed event comes with a reason, such as the sound not being heard or being an uninformative background like room tone. MiMo also sees the speech events as context, but it does not change their transcriptions, and non-speech vocal sounds such as laughs and sighs are labeled as sound effects. If the output is invalid, \eg it is not valid JSON or refers to an event that does not exist, we query MiMo again, for up to three attempts in total.

\paragraph{Source Identification} We form the units by splitting every sound event window at each scene cut inside it (\cref{sec:pipeline}). Source identification uses a single Qwen3.8 call per clip, which covers all events and their units. The model receives video frames at 2 FPS across the whole clip, the refined caption and units of every event, and the speaker registry from the diarizer. For each event, it lists the sources that produce the sound. For each source, it gives the source noun, the speaker id for speech, and whether the source is on- or off-screen in each unit. If a source enters or leaves the frame within a unit, the model can split the unit into on- and off-screen spans. Off-screen spans are not passed to the localization stage and do not receive boxes.

\paragraph{Localization} Localization uses one Qwen3.8 call per sound event window, which covers every on-screen span of every source in that window. For each span, the model receives the frame in the middle of the span, along with context frames at 2 FPS from 1s before to 1s after the span within the same shot. On the middle frame, it predicts a reference box for the instance that makes the sound and a description of its appearance that identifies it uniquely (\eg ``man with glasses in a light-blue button-down shirt'' in~\cref{fig:pipeline}). We then select four frames in each sound event unit for LocateAnything. LocateAnything~\cite{wang2025locateanything} takes one frame and the instance description and returns a box on a 0--1000 grid. If several on-screen sources are present on a selected frame, LocateAnything is queried once for each of them. When it returns more than one region for a source, we keep the region that overlaps the reference box from Qwen3.8.

\section{Ablation: Audio-Visual Refinement}
\label{sec:supp_pipeline_ablation}

We ablate the audio-visual refinement stage in our annotation pipeline, so that captions from the audio-only TAC2 are used directly for source identification and localization. 

\begin{table}[t]
\centering
\footnotesize
\setlength{\tabcolsep}{3pt}
\begin{tabular}{lccc}
\toprule
Metric & Full pipeline & w/o AV refinement & $\Delta$ \\
\midrule
\multicolumn{4}{l}{\textit{Dense audio-visual grounding}} \\
When$\uparrow$ & \textbf{81.6} & 68.4 & $-$13.2 \\
+What$\uparrow$ & \textbf{72.2} & 50.9 & $-$21.3 \\
+Where (Grounding F1)$\uparrow$ & \textbf{56.8} & 38.9 & $-$17.9 \\
\midrule
\multicolumn{4}{l}{\textit{Sound source localization}} \\
Single-sound CIoU$\uparrow$ & \textbf{78.5} & 78.1 & $-$0.4 \\
Mixed-sound CIoU$\uparrow$ & \textbf{70.5} & 68.3 & $-$2.2 \\
Multi-entity CIoU$\uparrow$ & \textbf{64.4} & 60.8 & $-$3.6 \\
Off-screen TN$\uparrow$ & 83.9 & \textbf{85.5} & $+$1.6 \\
\bottomrule
\end{tabular}
\caption{Annotation pipeline with and without audio-visual refinement. Results for dense audio-visual grounding on AVATAR-300 and sound source localization on AVATAR-500.}
\label{tab:supp_pipeline_ablation}
\end{table}

\cref{tab:supp_pipeline_ablation} shows that removing the refinement stage significantly hurts the pipeline at every level of dense audio-visual grounding. The largest drop is at +What (-21.3 points), since TAC2's audio-only captions often fail to name the correct source (\cref{sec:caption}). Overall, Grounding F1 drops by 17.9 points. For sound source localization, removing refinement lowers CIoU in every scenario, with the largest drops on multi-entity (-3.6 points) and mixed-sound clips (-2.2 points). Meanwhile, the off-screen TN rate is slightly higher (1.6 points), likely due to the trade-off in~\cref{sec:supp_tradeoff}.

\end{document}